\documentclass[10pt,twocolumn,letterpaper]{article}

\usepackage{algpseudocode}
\usepackage{booktabs}
\newcounter{prdalgorithm}
\usepackage[pagenumbers]{cvpr} 

\usepackage{colortbl}
\definecolor{prdblue}{RGB}{230,242,255}
\usepackage{multirow}

\usepackage{subcaption}

\definecolor{cvprblue}{rgb}{0.21,0.49,0.74}
\usepackage[pagebackref,breaklinks,colorlinks,allcolors=cvprblue]{hyperref}

\def\confName{CVPR}
\def\confYear{2027}

\title{Harnessing Intact Semantic Representation for Discrete Visual Generation}

\author{
Yueming Pan\textsuperscript{1},
Xiaolong Sun\textsuperscript{1},
Tianci Bi\textsuperscript{1},
Yongjian Zhang\textsuperscript{1},
Jingwen Fu\textsuperscript{2}\\
Ruoyu Feng\textsuperscript{3},
Shuyuan Tu\textsuperscript{4},
He Zhang\textsuperscript{2,*},
Chang Liu\textsuperscript{2,*},
Nanning Zheng\textsuperscript{1,*}\\[4pt]
\textsuperscript{1}State Key Laboratory of
Human-Machine Hybrid Augmented Intelligence,\\
Institute of Artificial Intelligence and Robotics,
Xi'an Jiaotong University\\
\textsuperscript{2}Zhongguancun Academy
\quad
\textsuperscript{3}Independent
\quad
\textsuperscript{4}Fudan University
}

\begin{document}

\twocolumn[{
\maketitle
\renewcommand\twocolumn[1][]{#1}

\begin{center}
    \centering
    \includegraphics[width=1\textwidth]{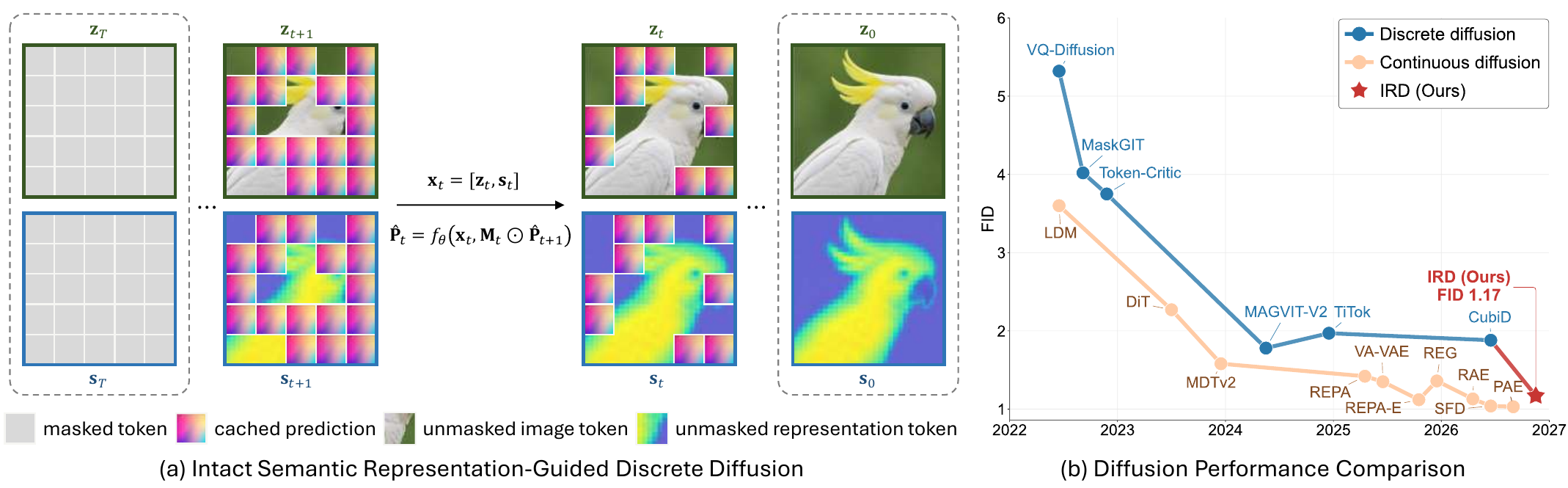}
    \captionsetup{hypcap=false}
    \captionof{figure}{
    \textbf{(a) Overview of IRD.}
    Our model jointly generates image and semantic representations via progressive unmasking, reusing previous predictions at still-masked positions to provide intact semantic guidance.
    \textbf{(b) Diffusion performance comparison.}
    IRD achieves an FID of 1.17 on ImageNet $256\times256$, substantially narrowing the generation quality gap between discrete and continuous diffusion.}

    \label{fig:teaser}
\end{center}

}
]

\maketitle

\begingroup
\renewcommand{\thefootnote}{*}
\footnotetext[0]{Corresponding authors.}
\endgroup

\begin{abstract}
Discrete diffusion for visual generation offers a promising path toward unified multimodal modeling through its compatibility with language models and efficient parallel sampling. However, its image generation quality still lags behind continuous diffusion models.
Recent advances in continuous diffusion have leveraged semantic priors from pretrained visual encoders to improve generation quality, yet their potential remains underexploited in discrete diffusion.
In this paper, we propose Intact Semantic Representation-Guided Discrete Diffusion (IRD), a framework that jointly generates semantic representations and reconstruction-oriented image latents, leveraging high-level semantic guidance while preserving low-level image details. 
We observe that vanilla joint modeling can predict meaningful semantic information even at early denoising stages, yet progressive unmasking in discrete diffusion retains only a subset of predicted tokens, 
preventing complete semantic information from being carried forward and hindering generation quality.
To overcome the limitation of incomplete  propagation, we introduce a dedicated self-conditioning mechanism, which reuses previous-step uncommitted predictions to provide intact semantic guidance throughout the denoising process.
Experiments on class-conditional ImageNet $256\times256$ demonstrate that IRD achieves a state-of-the-art FID of 1.17 among discrete diffusion methods, delivering generation quality comparable to leading continuous diffusion models.
Code will be publicly available at \url{https://github.com/yuemingPAN/IRD}.

\end{abstract}
    
\vspace{-3mm}
\section{Introduction}
\label{sec:intro}

Discrete visual generation has gained increasing attention for its compatibility with language models through a shared token prediction paradigm, offering a unified framework for visual and language generation. Among discrete generative approaches, masked discrete diffusion models (MDMs)~\cite{maskgit,tokencritic,dpc} have attracted growing interest for their ability to generate tokens in parallel, enabling more efficient sampling than autoregressive models~\cite{llamagen,var,RAR}. Recent studies~\cite{bai2025meissonic, yang2026mmada} further demonstrate the great potential of discrete diffusion in high-resolution image synthesis and unified multimodal modeling.
Despite these progress, the generation performance of discrete diffusion still falls short of the leading continuous diffusion models.

A promising direction for high quality image generation emerges from recent advances in continuous diffusion, where semantic representations from vision foundation models (VFMs) have been shown to substantially improve generation quality and training efficiency~\cite{REPA,SFD,RAE}.
In discrete diffusion, prior work has explored representation alignment~\cite{reddit} and direct generation solely in VFM representation spaces~\cite{cubid}. However, alignment-based methods leverage semantic priors only during training, limiting their potential in the denoising process, while generation in representation-based spaces is constrained by reconstruction fidelity. 
Since pretrained VFM representations provide rich high-level semantic priors while reconstruction-oriented image latents preserve fine-grained low-level details, we explore jointly modeling these complementary features for discrete diffusion, a paradigm that has already proven effective in continuous diffusion~\cite{redi,reg,SFD}.

\begin{figure}[t]
  \centering
  \includegraphics[width=\linewidth]{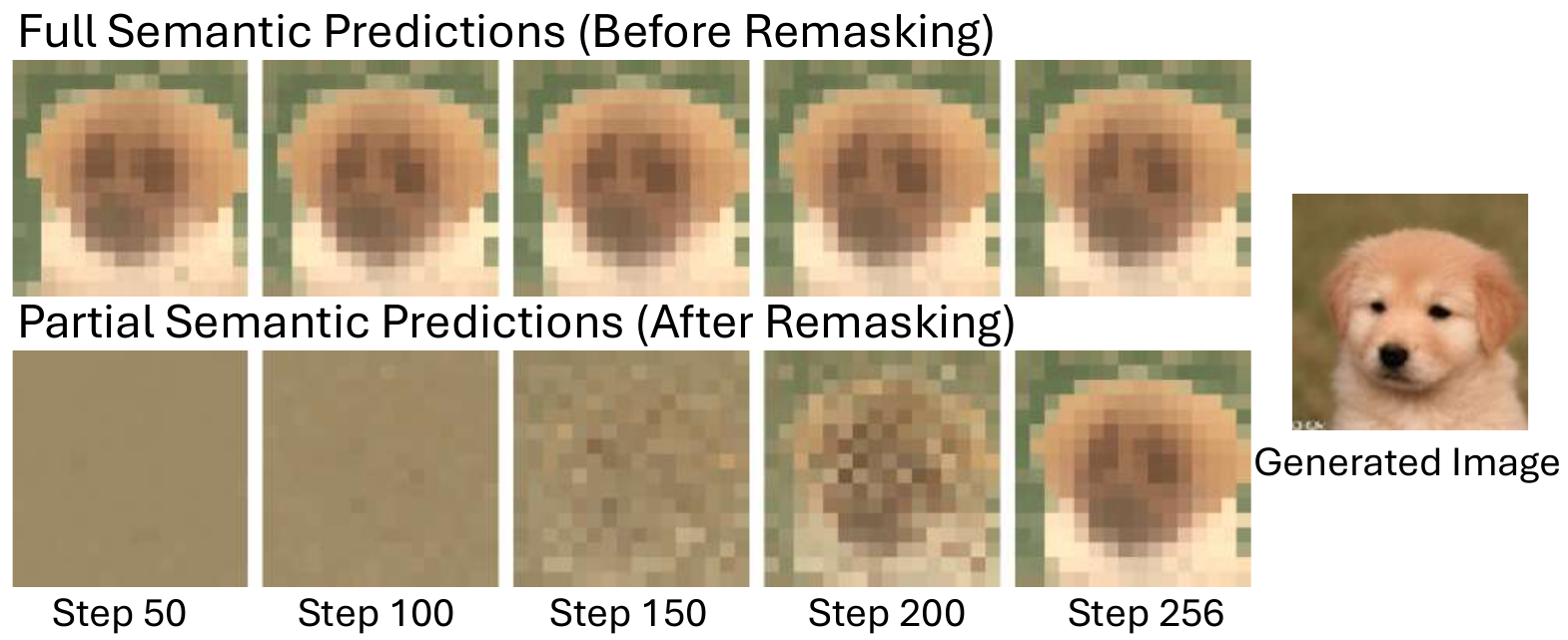}
  \vspace{-4mm}
  \caption{\textbf{Full vs. Partial semantic predictions during denoising.} The top row uses all predicted semantic tokens, while the bottom row uses only those retained after standard remasking. 
}
  \vspace{-6mm}
  \label{fig: full_vs_partial}
\end{figure}

We first implement a straightforward joint generation baseline in masked discrete diffusion. Although joint modeling improves generation quality over image-only modeling, it still underperforms alignment-based methods and generation in representation-based spaces~\cite{reddit,cubid}.
We attribute this to the incomplete information propagation under standard progressive unmasking in MDMs, which may limit the effective utilization of semantic priors during sampling.
To better understand this limitation, we visualize semantic representation predictions and their propagation during denoising. As shown in Figure~\ref{fig: full_vs_partial}, vanilla joint modeling can predict meaningful semantic information as early as 50 denoising steps. However, progressive unmasking commits only a subset of predicted tokens and remasks the remaining positions. As a result, subsequent denoising steps receive incomplete semantic guidance, diminishing the benefits of semantic priors and hindering generation performance. This motivates preserving intact semantic predictions across denoising steps to guide subsequent image generation.

To this end, we propose 
\emph{\textbf{I}ntact Semantic \textbf{R}epresentation-Guided Discrete \textbf{D}iffusion} (\textbf{IRD}), 
a joint image--representation modeling framework that enables intact semantic guidance throughout the denoising process. 
Specifically, IRD jointly models two complementary types of features: semantic representations that provide high-level semantic guidance and image latents that preserve low-level fine-grained visual details. We obtain semantic representations by compressing high-dimensional VFM representations using a pretrained Semantic VAE~\cite{SFD}, while image latents are extracted using SD-VAE~\cite{ldm}. Both latents are discretized through dimension-wise quantization~\cite{tokenbridge} and jointly modeled by a unified Diffusion Transformer with fine-grained masking~\cite{cubid}.
To address the incomplete propagation of semantic predictions and fully exploit their guidance during sampling, we introduce a dedicated self-conditioning mechanism that adapts self-conditioning~\cite{analogbits,scmdm} to joint image--representation generation.
Specifically, as illustrated in Figure~\ref{fig:teaser}(a), we preserve the previous step's predictions and reuse those at still-masked positions as conditions, which are fused with the current token embeddings. These cached predictions complement the already committed tokens, allowing intact semantic priors to continuously guide image generation. 

Our main contributions are summarized as follows:

\begin{itemize}
    \item We propose Intact Semantic Representation-Guided Discrete Diffusion (IRD), a joint image--representation modeling framework that combines the benefits of semantic guidance with high-fidelity image reconstruction.

    \item We identify incomplete semantic propagation during progressive unmasking as a key bottleneck in joint discrete diffusion, and introduce a dedicated self-conditioning mechanism that reuses previous predictions to provide intact semantic guidance.

    \item Our method achieves a state-of-the-art FID of 1.17 on class-conditional ImageNet \(256\times256\) among masked discrete diffusion methods, achieving comparable generation quality to their leading continuous counterparts.
\end{itemize}

\vspace{-1mm}
\section{Related Work}

\vspace{-0.5mm}
\subsection{Discrete Visual Generation}
\vspace{-0.5mm}
Discrete visual generation models images as sequences of discrete tokens, sharing a common token prediction paradigm with language models and offering a promising path toward unified multimodal generation. Autoregressive models~\cite{llamagen,var} generate tokens sequentially, requiring a large number of decoding steps. In contrast, masked discrete diffusion models~\cite{maskgit,tokencritic,dpc,reddit,cubid} enable parallel token prediction through iterative denoising, improving sampling efficiency. Despite substantial advances in discrete diffusion~\cite{reddit,cubid}, its generation quality still lags behind leading continuous diffusion models. Our work further narrows this gap by improving the generation quality of masked discrete diffusion through joint image--representation modeling with intact semantic guidance.

\subsection{Semantic Representation Enhanced Diffusion}
Recent studies have leveraged semantic priors from pretrained visual encoders to improve generation quality and training efficiency in continuous diffusion. These approaches typically align visual representations with VAE latents~\cite{vavae} or diffusion features~\cite{REPA}, generate images in representation-based latent spaces~\cite{RAE,svg,VFMTok}, or jointly model semantic representations and image latents~\cite{reg,redi,SFD}. In discrete diffusion, ReDDiT~\cite{reddit} incorporates representation alignment during training, while CubiD~\cite{cubid} directly generates pretrained visual representation tokens. However, alignment-based methods leverage semantic priors only during training, without explicit representation guidance at inference, thereby limiting the impact of semantic representations. And generation in representation-based spaces faces the challenges of high-dimensional discrete modeling and limited reconstruction fidelity. Building on the success of joint modeling in continuous diffusion, we jointly generate compact semantic representations and reconstruction-oriented image latents in discrete diffusion, enabling semantic guidance throughout generation while preserving high-fidelity image reconstruction.

\subsection{Self Conditioning}
Self-conditioning improves iterative generation by conditioning the denoiser on its previous predictions. For discrete image generation, Analog Bits~\cite{analogbits} introduces self-conditioning in continuous bit diffusion, while SCMDM~\cite{scmdm} extends this mechanism to absorbing-mask diffusion models across multiple modalities. Recent studies in diffusion language modeling further explore cross-step information reuse. Soft-Masked Diffusion~\cite{softmask} incorporates previous predictions into masked embeddings, while Loopholing Discrete Diffusion~\cite{loopholing} preserves predictive information through a deterministic latent pathway. Residual Context Diffusion~\cite{rcd} recycles discarded token representations as contextual residuals. 
While these methods primarily apply self-conditioning within a single feature space, our work extends this to joint image--representation generation, aiming to preserve intact semantic predictions across denoising steps to guide subsequent image generation.
\section{Method}

\begin{figure*}[t]
    \raggedright
    \includegraphics[width=1.0\textwidth]{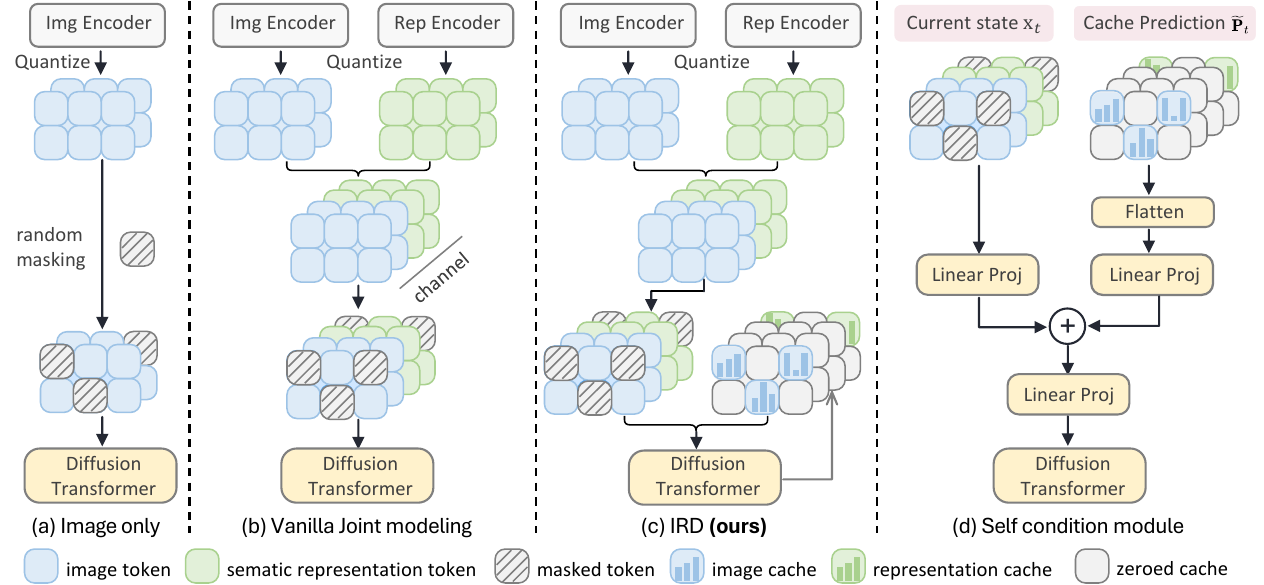}
    \caption{\textbf{Overview of Intact Semantic Representation-Guided Discrete Diffusion (IRD).} (a) Image-only generation without semantic guidance. (b) Vanilla joint modeling generates semantic representations and image latents, but progressive unmasking propagates only partially committed predictions. (c) IRD reuses cached predictions from previous step through self-conditioning, enabling intact semantic guidance. (d) Self-conditioning module integrates previous predictions with the current masked state.}
    \vspace{-4mm}
    \label{fig:overview}
\end{figure*}

We aim to improve discrete diffusion by leveraging pretrained semantic representations. As illustrated in Figure~\ref{fig:overview}, image-only modeling lacks explicit semantic information, while vanilla joint modeling introduces semantic representations but propagates only committed tokens across denoising steps. Our proposed Intact Semantic Representation-Guided Discrete Diffusion (IRD) caches previous predictions through self-conditioning to provide intact semantic guidance. 
We first review masked discrete diffusion in Section~\ref{sec:preliminaries}, then present our joint modeling framework and self-conditioning mechanism in Section~\ref{IRD}, followed by training and inference procedures in Section~\ref{sec:training_inference}.

\subsection{Preliminaries}
\label{sec:preliminaries}

\noindent\textbf{Dimension-wise Quantization.}
To preserve the high reconstruction fidelity of pretrained continuous autoencoders while enabling discrete token modeling, we adopt a training-free dimension-wise quantization~\cite{tokenbridge,cubid} method. Given a latent feature map $\mathbf{z}\in\mathbb{R}^{h\times w\times d}$, each continuous value is independently quantized into $L$ discrete levels:
\begin{equation}
    x_{i,j,k} = \operatorname{Quantize}(z_{i,j,k};L),
\end{equation}
where $x_{i,j,k}$ denotes the discrete token at spatial position $(i,j)$ and channel $k$, and yielding a discrete token tensor $\mathbf{x}\in\{0,\ldots,L-1\}^{h\times w\times d}$.

\vspace{-4mm}
\paragraph{Fine-grained Masked Modeling.}
Dimension-wise quantization represents each latent scalar as an individual discrete token, naturally enabling element-wise masking across spatial and channel dimensions. We therefore adopt fine-grained masking~\cite{cubid} during training. Given a sampled masking ratio $r$, we randomly select $\lfloor r\times h \times w \times d\rfloor$ scalar tokens to mask, and obtain the corrupted tokens $\tilde{\mathbf{x}}$ and a binary mask
$\mathbf{M}\in\{0,1\}^{h\times w\times d}$.
We define $\phi(\cdot)$ as the conversion that dequantizes visible tokens into continuous value and replaces masked entries with a learnable value. To avoid the quadratic attention cost over $h \times w \times d$ scalar tokens, the $d$ scalar values at each spatial position in $\phi(\tilde{\mathbf{x}})$ are grouped into a $d$-dimensional feature vector. This keeps the Transformer sequence length at $h \times w$, while a prediction head produces $d\times L$ logits per spatial position. The model is trained to predict the original discrete token categories at masked positions using cross-entropy:
\begin{equation}
    \mathcal{L}_{\mathrm{MDM}}
    =-\mathbb{E}_{\mathbf{x},\mathbf{M}}
    \left[
    \sum_{i:M_i=1}
    \log p_{\theta}(x_i\mid\tilde{\mathbf{x}})
    \right].
\end{equation}

\subsection{Intact Representation-Guided Diffusion}
\label{IRD}
We jointly model image latents and semantic representations
to provide semantic guidance for image generation.
As shown in Figure~\ref{fig: full_vs_partial}, the model
predicts meaningful semantic information early in
denoising, but progressive unmasking carries forward only
part of these predictions. We therefore introduce
a dedicated self-conditioning mechanism to preserve previous
predictions across denoising steps, allowing
subsequent image generation to benefit from the intact
semantic information.

\vspace{-4mm}
\paragraph{Joint Image--Representation Modeling.}
As illustrated in Figure~\ref{fig:overview}(a)--(b), we extend image-only modeling to jointly generate semantic representations from a frozen vision foundation model and reconstruction-oriented image latents within a unified masked discrete diffusion framework. This design leverages high-level semantic information while preserving low-level image details.

Given an image $\mathbf{I}$, a pretrained SD-VAE encoder~\cite{ldm} $\mathcal{E}_z$ extracts image latents $\mathbf{z}$. Since original high-dimensional VFM features introduce substantial modeling complexity and contain redundant information, we employ a pretrained Semantic VAE encoder~\cite{SFD} $\mathcal{E}_s$ to compress features extracted by a frozen VFM $f(\cdot)$ into compact semantic representations $\mathbf{s}$:
\begin{equation}
\begin{aligned}
\mathbf{z} &= \mathcal{E}_z(\mathbf{I})
    \in \mathbb{R}^{N\times C_z},\\
\mathbf{s} &= \mathcal{E}_s(f(\mathbf{I}))
    \in \mathbb{R}^{N\times C_s},
\end{aligned}
\end{equation}
where $N=h \times w$ denotes the number of spatial tokens, $C_z$ and $C_s$ denote the image and semantic latent channel dimensions. 
We apply dimension-wise quantization separately to the image
and semantic latents, then concatenate the resulting discrete
tokens along the channel dimension:
\begin{equation}
\begin{gathered}
\mathbf{z}_{0}=\operatorname{Quantize}(\mathbf{z};L),
\quad
\mathbf{s}_{0}=\operatorname{Quantize}(\mathbf{s};L),\\
\mathbf{x}_0=[\mathbf{z}_{0},\mathbf{s}_{0}]
\in\{0,\ldots,L-1\}^{N\times C}.
\end{gathered}
\end{equation}
Here, $\mathbf{z}_{0}$ and $\mathbf{s}_{0}$ denote the
clean discrete image and semantic tokens, respectively,
$C=C_z+C_s$, and $[\cdot,\cdot]$ denotes channel-wise
concatenation.

We employ a bidirectional Transformer to jointly model both types of discrete tokens. We apply fine-grained masking to $\mathbf{x}_0$ to obtain the current masked joint state $\mathbf{x}_t$, with $\mathbf{M}_t$ indicating masked positions. Following Section~\ref{sec:preliminaries}, $\phi(\mathbf{x}_t)$ converts visible tokens into dequantized values and replaces masked entries with a learnable value. At each spatial position, the $C$ scalar values are concatenated into a feature vector, forming a sequence of $N$ spatial tokens. 
A unified prediction head produces logits from the current
masked state $\mathbf{x}_t$. Applying softmax over the $L$
categories yields predicted categorical probability distributions
$\hat{\mathbf{P}}_t\in[0,1]^{N\times C\times L}$
for each scalar component of the clean tokens $\mathbf{x}_0$.
Shared attention enables semantic information to guide image latent prediction. 

\begin{figure*}[t]
\centering
\small
\renewcommand{\arraystretch}{1.05}
\setlength{\tabcolsep}{0pt}

\begin{tabular}{
    @{}
    p{1.3em}
    @{\hspace{0.4em}}
    p{\dimexpr0.485\textwidth-1.7em\relax}
    @{}
    p{0.03\textwidth}
    @{}
    p{1.3em}
    @{\hspace{0.4em}}
    p{\dimexpr0.485\textwidth-1.7em\relax}
    @{}
}
\cmidrule[0.8pt]{1-2}
\cmidrule[0.8pt]{4-5}

\multicolumn{2}{@{}l}{%
  \refstepcounter{prdalgorithm}\label{alg:training}%
  \textbf{Algorithm~\theprdalgorithm} Training}
& &
\multicolumn{2}{@{}l@{}}{%
  \refstepcounter{prdalgorithm}\label{alg:sampling}%
  \textbf{Algorithm~\theprdalgorithm} Sampling}
\\

\cmidrule[0.4pt]{1-2}
\cmidrule[0.4pt]{4-5}

1:
& \textbf{repeat}
& & 1:
& Initialize
  $\mathbf{x}_T\gets[\mathrm{MASK}]^{N\times C}$,
  $\mathbf{M}_T\gets\mathbf{1}$, and
  $\hat{\mathbf{P}}_{T+1}\gets\mathbf{0}$
\\

2:
& \hspace*{1em}Sample clean joint tokens
  $(\mathbf{x}_0,y)$ and masking ratio $r$
& & 2:
& Independently sample fixed random orders $\pi_z,\pi_s$
\\

3:
& \hspace*{1em}Apply fine-grained masking to obtain
  $\mathbf{x}_t,\mathbf{M}_t$
& & 3:
& \textbf{for} $t=T,\ldots,1$ \textbf{do}
\\

4:
& \hspace*{1em}Initialize
  $\widetilde{\mathbf{P}}_{t,\xi}\gets\mathbf{0}$
& & 4:
& \hspace*{1em}$\widetilde{\mathbf{P}}_t
  \gets\mathbf{M}_t\odot\hat{\mathbf{P}}_{t+1}$
\\

5:
& \hspace*{1em}With $50\%$ probability, set
  $\widetilde{\mathbf{P}}_{t,\xi}
  \gets\mathbf{M}_t\odot
  \operatorname{sg}\!\left(
  f_\theta(\mathbf{x}_t,y,\mathbf{0})\right)$
& & 5:
& \hspace*{1em}$\hat{\mathbf{P}}_t
  \gets f_\theta(
  \mathbf{x}_t,y,\widetilde{\mathbf{P}}_t)$
\\

6:
& \hspace*{1em}Predict
  $\hat{\mathbf{P}}_t
  \gets f_\theta(
  \mathbf{x}_t,y,\widetilde{\mathbf{P}}_{t,\xi})$
& & 6:
& \hspace*{1em}$\mathbf{x}_{t-1},\mathbf{M}_{t-1}
  \gets\operatorname{Unmask}\!\left(
  \mathbf{x}_t,\hat{\mathbf{P}}_t,t;
  \pi_z,\pi_s\right)$
\\

7:
& \hspace*{1em}Update $\theta$ using cross-entropy loss Eq~\ref{eq:training_loss}
& & 7:
& \textbf{end for}
\\

8:
& \textbf{until} converged
& & 8:
& Decode
  $\hat{\mathbf{z}}=\phi(\mathbf{z}_0)$,
  $\hat{\mathbf{I}}=\mathcal{D}_z(\hat{\mathbf{z}})$;
  \textbf{return} $\hat{\mathbf{I}}$
\\

\cmidrule[0.8pt]{1-2}
\cmidrule[0.8pt]{4-5}
\end{tabular}
\vspace{-5mm}
\end{figure*}

\vspace{-4mm}
\paragraph{Dedicated Self-Conditioning.}
As mentioned in Figure~\ref{fig: full_vs_partial}, although vanilla joint modeling can predict rich semantic information at early denoising stages, progressive unmasking propagates only committed token values and discards predictions at still-masked positions. To address incomplete information propagation, we introduce a dedicated self conditioning mechanism. As illustrated in Figure~\ref{fig:overview}(c), it reuses previous cached predictions as additional conditions, complementing the committed tokens.

Specifically, at sampling step $t$, we construct the self-conditioning cache from the full categorical probability distributions predicted at step $t+1$. Unlike committed tokens that retain a single discrete value, these distributions preserve the model's previous predictive beliefs and uncertainty over alternative categories, avoiding information loss from hard discretization. Since previous estimates of $\mathbf{x}_0$ may be inaccurate, retaining soft predictions reduces the risk of propagating erroneous decisions and allows subsequent denoising steps to refine these estimates.
Given the current binary mask $\mathbf{M}_t$, the cache
is defined as:
\begin{equation}
\widetilde{\mathbf{P}}_t
=
\mathbf{M}_t \odot \hat{\mathbf{P}}_{\,t+1},
\label{eq:sc_cache}
\end{equation}
where only predictions at still-masked positions are retained,
while entries at committed positions are set to zero.
Thus, committed token values are preserved in the current
state $\mathbf{x}_t$, while the cache provides soft
predictions for unresolved positions, enabling intact
semantic information to persist across denoising steps.

As illustrated in Figure~\ref{fig:overview}(d),
the current masked state $\mathbf{x}_t$ and cached predictions $\widetilde{\mathbf{P}}_t$ are
projected separately and fused before entering the
shared Transformer.
Specifically, we flatten the channel and category dimensions of
the cache into
$\widetilde{\mathbf{p}}_t\in[0,1]^{N\times CL}$.
The fused input features are computed as:
\begin{equation}
\mathbf{h}_t
=
\mathbf{W}_f
\left[
\mathbf{W}_{\mathrm{in}}\phi(\mathbf{x}_t);
\mathbf{W}_{\mathrm{sc}}\widetilde{\mathbf{p}}_t
\right],
\label{eq:sc_fusion}
\end{equation}
where $\phi(\cdot)$ converts discrete tokens into
continuous scalar values, replacing masked entries
with a learnable mask value, $[\cdot;\cdot]$
denotes channel-wise concatenation.
$\mathbf{W}_{\mathrm{in}}$ and
$\mathbf{W}_{\mathrm{sc}}$ project the current state
and cached predictions into the Transformer hidden
space, respectively, while $\mathbf{W}_f$ fuses
their concatenated features. The cache projection $\mathbf{W}_{\mathrm{sc}}$
is zero-initialized, and the fusion projection
$\mathbf{W}_f$ is initialized with identity mappings, 
so self-conditioning initially leaves the input
features unchanged and learns to use the cached predictions during training.
The resulting features are fed into the shared
Transformer for joint token prediction.

\subsection{Training and Inference}
\label{sec:training_inference}
The training and sampling procedures are summarized in
Algorithms~\ref{alg:training} and~\ref{alg:sampling}, respectively.

\vspace{-3mm}
\paragraph{Training.}
We first sample the masking ratio $r$ from a mixture
distribution:
\begin{equation}
r \sim
\begin{cases}
\mathrm{TruncNorm}(\mu=1.0,\sigma;[0,1.0]),
& 95\%,\\
\cos\left(\frac{\pi}{2}u\right),\
u\sim\mathcal{U}(0,1),
& 5\%.
\end{cases}
\end{equation}
Here, $\mu$ and $\sigma$ are the mean and standard
deviation of the truncated Gaussian distribution. This mixture emphasizes high masking
ratios while also including coverage of lower masking ratios.
Given $r$, we apply fine-grained masking to the clean
joint tokens $\mathbf{x}_0$ to obtain $\mathbf{M}_t$
and $\mathbf{x}_t$. The model is trained to predict
the clean tokens using a cross-entropy
objective:
\begin{equation}
\mathcal{L}
=
-\mathbb{E}\left[
\sum_{i:M_i=1}
\log p_\theta
\left(
x_{0,i}\mid
\mathbf{x}_t,y,\widetilde{\mathbf{P}}_{t,\xi}
\right)
\right],
\label{eq:training_loss}
\end{equation}
where $x_{0,i}$ denotes the ground-truth discrete category of the \(i\)-th scalar token, $\mathbf{x}_t$ denotes the masked joint tokens,
$y$ is the class label, and
$\widetilde{\mathbf{P}}_{t,\xi}$ is the
self-conditioning cache controlled by
$\xi\sim\operatorname{Bernoulli}(p_{\mathrm{sc}})$.
We set $p_{\mathrm{sc}}=0.5$.

When self-conditioning is enabled, we first perform a forward pass without self-conditioning to obtain predicted categorical distributions on the same masked input. These predictions are detached and masked by $\mathbf{M}_t$ to construct the self-conditioning cache for a second forward pass. Otherwise, the cache is set to zero and only a single forward pass is performed.
Both passes share the same masked input and class-conditioning decision, with gradients propagated only through the final forward pass.

\vspace{-4mm}
\paragraph{Inference.}
Generation starts from a fully masked joint latent with an empty self-conditioning cache. At each step, the model jointly predicts the categorical distributions of image and representation scalars, conditioned on the committed discrete state and the previous probability cache. Following a cosine schedule, we progressively commit a subset of masked scalars according to fixed random orders sampled independently for the two representations. 

Meanwhile, the predicted categorical probabilities are retained as the self-conditioning cache for the next step. This allows uncommitted predictions to inform subsequent denoising without additional model evaluations. After all scalars are committed, we denormalize the generated image latents and decode them into an RGB image using the pretrained SD-VAE decoder.

\section{Experiments}
\label{sec:experiments}

\subsection{Experimental Setup}
\label{sec:exp_setup}

\paragraph{Joint Token Construction.}
We employ the SD-VAE f16d32 from LightningDiT~\cite{vavae} to encode images into 32-channel latents. For semantic representations, we use DINOv2-B with registers~\cite{dinov2,registers}, followed by a pretrained SemVAE~\cite{SFD} that compresses the extracted features into 16-channel latents. For each $256\times256$ image, we extract image and semantic latents at a spatial resolution of $16\times16$. We quantize the two latents separately using 64 discrete levels, then concatenate the resulting tokens along the channel dimension to form a 48-channel joint token tensor. We apply fine-grained masking~\cite{cubid} independently across spatial and channel dimensions.
\vspace{-4mm}
\paragraph{Training and Inference.}
We train IRD on ImageNet-1K~\cite{imagenet} with batch sizes
of 1024 for the Small and Base models and 2048 for the Large
and XL models, a base learning rate of $5\times10^{-5}$ scaled with batch size, the AdamW optimizer, weight decay of 0.05, and gradient clipping at norm 3.0. The learning rate follows a cosine schedule with 100 epochs of warmup. Self-conditioning is applied with a probability of 0.5 during training follwing Analog Bits~\cite{analogbits}. Ablation studies are conducted for 200 epochs with 256 sampling steps using a cosine unmasking schedule, while final results are reported after 800 epochs of training.

\vspace{-4mm}
\paragraph{Evaluation Protocol.}
We evaluate generation quality and sample diversity using Fréchet Inception Distance (FID)~\cite{fid}, Inception Score (IS)~\cite{is}, Precision and Recall~\cite{ recall}. All metrics are computed on 50K generated samples following the standard ADM evaluation protocol~\cite{adm}.

\subsection{Main Results}
\label{sec:main_results}

\begin{table}[t]
\centering
\caption{\textbf{Effect of semantic representation guidance.}
All comparisons use small model trained for 800 epochs.
}
\label{tab:semantic_guidance}
\fontsize{9.1}{10.9}\selectfont
\begin{tabular}{lccc}
\toprule
Model & Rep. Guidance & FID$\downarrow$ & IS$\uparrow$ \\
\midrule
Image-only & None & 8.17 & 140.1 \\
Vanilla Joint & Partial & 7.49 & 149.3 \\
\rowcolor{prdblue}
IRD & Intact & \textbf{2.18} & \textbf{239.2} \\
\bottomrule
\end{tabular}
\vspace{-2mm}
\end{table}

\begin{figure}[t]
  \centering
  \includegraphics[width=\linewidth]{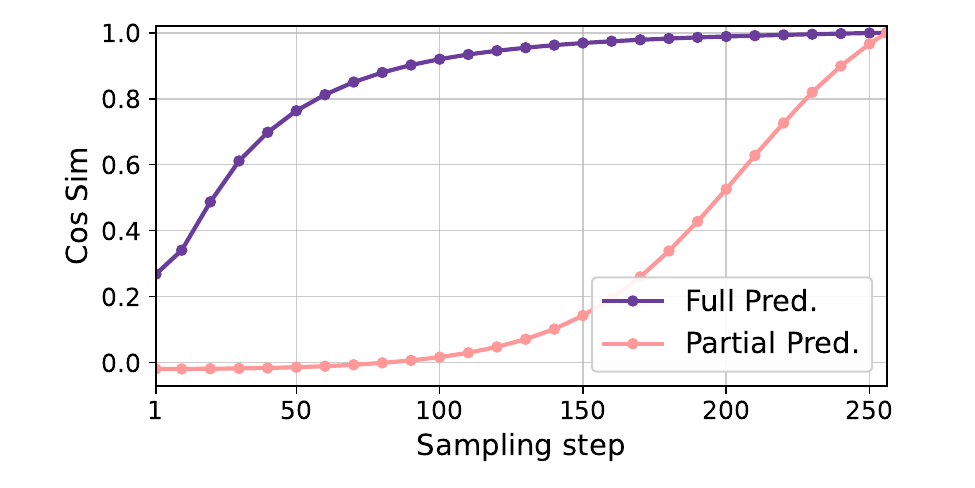}
  \vspace{-7mm}
\caption{\textbf{Feature evolution during denoising.}
Cosine similarity between intermediate and final generated features, averaged over 1,000 samples. Full predictions approach 0.8 similarity within 50 steps, while partial predictions lag far behind.}
  \vspace{-5mm}
  \label{fig:semantic_convergence}
\end{figure}

\begin{figure}[t]
  \centering
  \includegraphics[width=\linewidth]{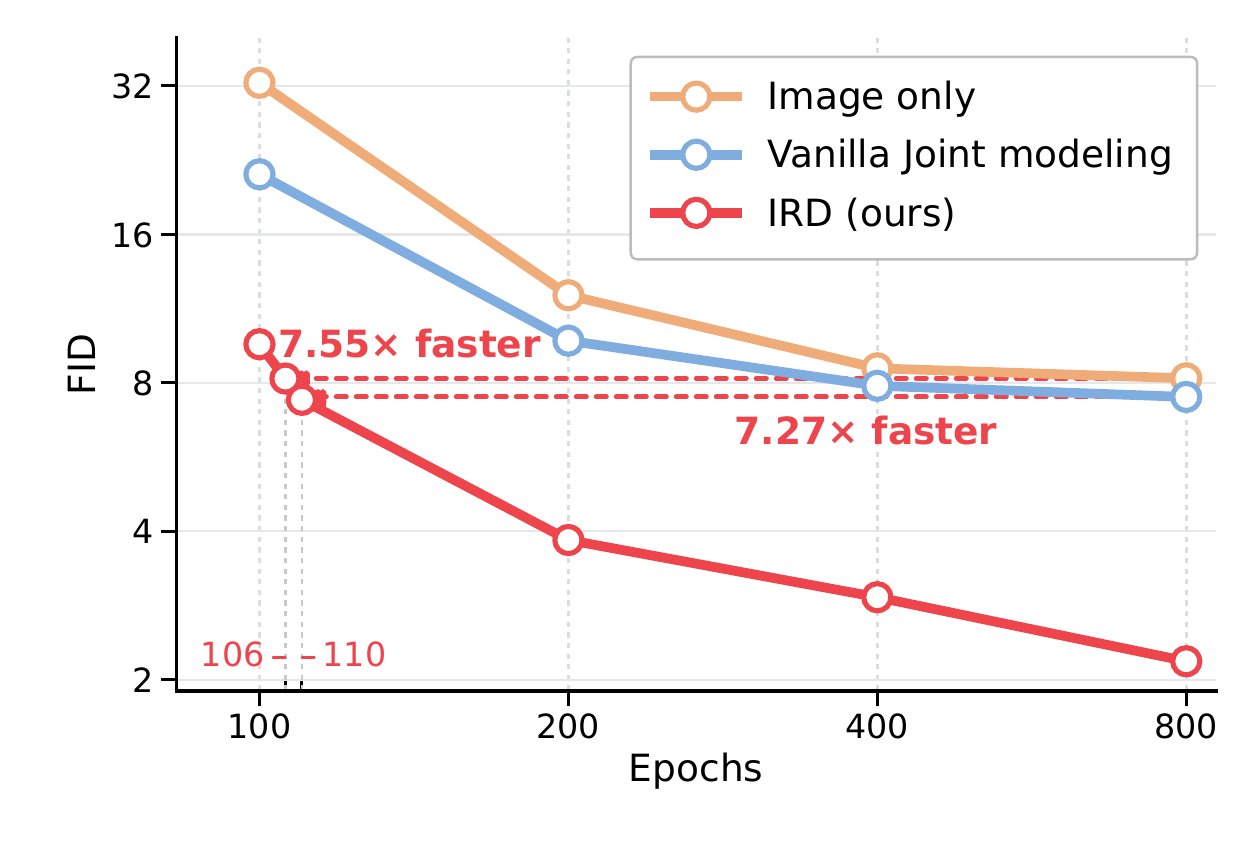}
  \vspace{-9mm}
  \caption{\textbf{Training convergence on ImageNet $256\times256$.} IRD achieves comparable FID to image-only generation and vanilla joint modeling with 7.55$\times$ and 7.27$\times$ fewer training epochs.}
  \vspace{-5mm}
  \label{fig:training_convergence}
\end{figure}

\begin{table*}[t]
\centering
\caption{\textbf{Comparison with state-of-the-art image generation methods on ImageNet $256\times256$.} Results with superscript ``re'' denotes rejection sampling, $^{*}$ indicates results obtained with AutoGuidance~\cite{autoguidance} as reported in the original work.}
\vspace{-1mm}
\label{tab:sota_comparison}
\scriptsize
\setlength{\tabcolsep}{3.0pt}
\renewcommand{\arraystretch}{1.08}
\resizebox{\textwidth}{!}{%
\begin{tabular}{lcc*{8}{c}}
\toprule
\multicolumn{1}{l}{\multirow[c]{2}{*}[-0.8ex]{\textbf{Method}}} & \multirow[c]{2}{*}[-0.8ex]{\textbf{Epochs}} & \multirow[c]{2}{*}[-0.8ex]{\textbf{\#Params}} & \multicolumn{4}{c}{\fontsize{6.3}{7.5}\selectfont\textbf{Generation@256 w/o guidance}} & \multicolumn{4}{c}{\fontsize{6.3}{7.5}\selectfont\textbf{Generation@256 w/ guidance or re}} \\
\cmidrule(lr){4-7}\cmidrule(lr){8-11}
& & & \makebox[3.8em][c]{gFID$\downarrow$} & \makebox[3.8em][c]{IS$\uparrow$} & \makebox[3.8em][c]{Prec.$\uparrow$} & \makebox[3.8em][c]{Rec.$\uparrow$} & \makebox[3.8em][c]{gFID$\downarrow$} & \makebox[3.8em][c]{IS$\uparrow$} & \makebox[3.8em][c]{Prec.$\uparrow$} & \makebox[3.8em][c]{Rec.$\uparrow$} \\
\midrule
\multicolumn{11}{l}{\bfseries\itshape Discrete autoregressive models} \\
\midrule
LlamaGen~\cite{llamagen} & 300 & 3.1B & 9.38 & 112.9 & 0.69 & 0.67 & 2.18 & 263.3 & 0.81 & 0.58 \\
VAR~\cite{var} & 350 & 2.0B & 2.16 & 288.7 & 0.81 & 0.61 & 1.97 & 334.7 & 0.81 & 0.61 \\
RAR-XXL~\cite{RAR} & 400 & 1.5B & 3.85 & 176.2 & 0.78 & 0.61 & 1.48 & 326.0 & 0.80 & 0.63 \\
VFMTok-3B~\cite{VFMTok} & 200 & 3.1B & 2.04 & 267.6 & 0.82 & 0.61 & 2.07 & 280.4 & 0.81 & 0.62 \\
\midrule
\multicolumn{11}{l}{
    \textbf{\textit{Continuous diffusion models}}
}\\
\midrule
REPA~\cite{REPA}
& 800 & 675M
& 5.90 & - & - & -
& 1.42 & 305.7 & 0.80 & 0.65 \\

REG~\cite{reg}
& 800 & 677M
& 1.80 & 230.8 & 0.77 & 0.66
& 1.36 & 299.4 & 0.77 & 0.66 \\

ReDi~\cite{redi}
& 800 & 675M
& 3.30 & 188.9 & 0.74 & 0.68
& 1.61 & 295.1 & 0.78 & 0.64 \\

\textcolor{gray}{RAE$^{*}$}~\cite{RAE} & \textcolor{gray}{800} & \textcolor{gray}{839M} & \textcolor{gray}{1.51} & \textcolor{gray}{242.9} & \textcolor{gray}{0.79} & \textcolor{gray}{0.63} & \textcolor{gray}{1.13} & \textcolor{gray}{262.6} & \textcolor{gray}{0.78} & \textcolor{gray}{0.67} \\

\textcolor{gray}{SFD$^{*}$}~\cite{SFD} & \textcolor{gray}{800} & \textcolor{gray}{675M} & \textcolor{gray}{2.54} & \textcolor{gray}{191.7} & \textcolor{gray}{0.75} & \textcolor{gray}{0.67} & \textcolor{gray}{1.06} & \textcolor{gray}{267.0} & \textcolor{gray}{0.78} & \textcolor{gray}{0.67} \\
\midrule
\multicolumn{11}{l}{\bfseries\itshape Discrete diffusion models} \\
\midrule
MaskGIT~\cite{maskgit} & 300 & 227M & 6.18 & 182.1 & 0.80 & 0.51 & 4.02$^{\mathrm{re}}$ & 355.6$^{\mathrm{re}}$ & 0.83 & 0.50 \\
Token-Critic~\cite{tokencritic} & 1200 & 368M & 4.69 & 174.5 & 0.76 & 0.53 & 3.75$^{\mathrm{re}}$ & 287.0$^{\mathrm{re}}$ & 0.75 & 0.55 \\
TiTok-S-128~\cite{titok} & 800 & 287M & 4.44 & 168.2 & -- & -- & 1.97 & 281.8 & -- & -- \\
MAGVIT-v2~\cite{MAGVIT-v2} & 1080 & 307M & 3.65 & 200.5 & -- & -- & 1.78 & 319.4 & -- & --\\
MaskBit~\cite{maskbit} & 1080 & 305M  & -- & -- & -- & -- & 1.52 & 328.6  & -- & --\\
ReDDiT-XLf8~\cite{reddit} & 400 & 675M & -- & -- & -- & -- & 1.61 & 318.5 & -- & -- \\
CubiD-XXL~\cite{cubid} & 800 & 3.7B & 2.02 & 214.8 & 0.81 & 0.61 & 1.88 & 247.0 & 0.83 & 0.58 \\
Vanilla Joint-L & 800 & 936M & 2.45 & 232.7 & 0.80 & 0.59 & 2.30 & 276.5 & 0.82 & 0.58 \\
\rowcolor{prdblue}
\textbf{IRD-L} & 800 & 945M & 1.28 & 260.6 & 0.77 & 0.66 & 1.27 & 261.7 & 0.77 & 0.67 \\
\rowcolor{prdblue}
\textbf{IRD-XL} & 800 & 1.5B & 1.17 & 272.3 & 0.76 & 0.68 & 1.17 & 272.6 & 0.76 & 0.68 \\
\bottomrule
\end{tabular}}
\vspace{-2mm}
\end{table*}

\begin{figure*}
  \centering
  \includegraphics[width=\textwidth]{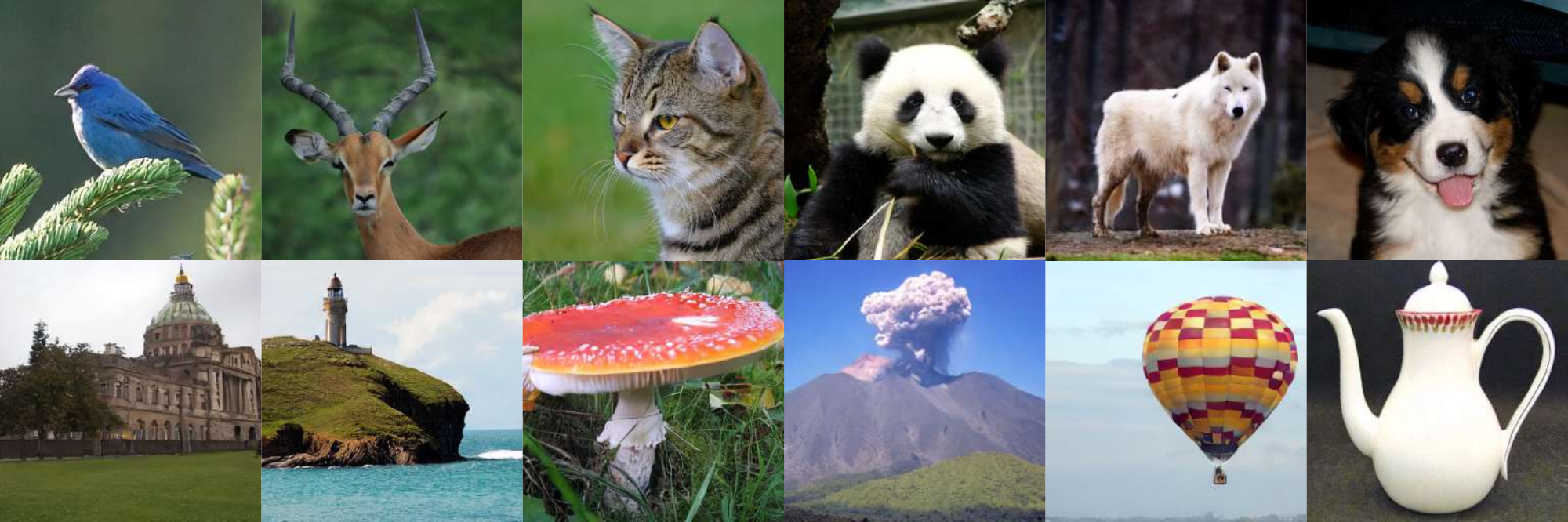}
  \vspace{-5mm}
  \caption{\textbf{Qualitative samples from our model trained at 256$\times$256 resolution.}}
  \label{fig:qualitative_samples}
  \vspace{-4mm}
\end{figure*}

\paragraph{Effect of Intact Semantic Representation Guidance.}
We analyze the effectiveness of semantic representation guidance in discrete image generation. 
Table~\ref{tab:semantic_guidance} compares image-only
modeling, vanilla joint modeling, and IRD using the Small
model trained for 800 epochs. Vanilla joint modeling
improves FID from 8.17 to 7.49 and IS from 140.1 to 149.3,
but the gains remain marginal.
Figure~\ref{fig:semantic_convergence} illustrates the
semantic information evolution during progressive unmasking:
averaged over 1,000 samples, features from full predictions
approach a cosine similarity of 0.8 with the final generated
features within 50 denoising steps, while partial predictions
containing only committed tokens remain weakly correlated
until much later.
IRD preserves these early semantic predictions through
self-conditioning, complementing committed tokens to
provide intact guidance across denoising steps.
This reduces FID to 2.18 and increases IS to 239.2,
a 70.9\% reduction in FID relative to vanilla joint modeling,
demonstrating preserving intact semantic predictions is critical for fully exploiting pretrained representation priors in discrete diffusion.

Figure~\ref{fig:training_convergence} further shows that
IRD accelerates training convergence. IRD achieves an FID
of 8.16 at 106 epochs, matching the image-only baseline
trained for 800 epochs (8.17), and reaches 7.39 at
110 epochs, outperforming vanilla joint modeling at
800 epochs (7.49). This reduces the required training
epochs by factors of 7.55 and 7.27, respectively,
showing that intact representation guidance improves
both generation quality and training efficiency.

\vspace{-4mm}
\paragraph{Comparison with State-of-the-Art Methods.}
Table~\ref{tab:sota_comparison} compares IRD with state-of-the-art image generation methods on class-conditional ImageNet $256\times256$.
Without classifier-free guidance, IRD-L achieves an FID of 1.28, outperforming prior discrete generative models, including CubiD-XXL (2.02) and VFMTok-3B (2.04), with substantially fewer parameters.
Scaling to IRD-XL further reduces FID to 1.17, achieving the best unguided performance among all compared discrete and continuous generative models, surpassing leading continuous diffusion models such as RAE (1.51) and REG (1.80).
With guidance, IRD-XL achieves an FID of 1.17, outperforming strong discrete diffusion models such as MaskBit (1.52) and ReDDiT-XLf8 (1.61), while approaching leading continuous models RAE (1.13) and SFD (1.06), both using AutoGuidance~\cite{autoguidance}.
These results establish IRD as a state-of-the-art discrete diffusion model, substantially narrowing the generation quality gap between discrete and continuous diffusion, as illustrated in Figure~\ref{fig:teaser}(b).

\begin{table}[t]
\centering
\caption{\textbf{Ablation studies on self-conditioning design, VFM representation encoders, and model scaling.}}
\label{tab:ablation_studies}
\captionsetup[subtable]{font=footnotesize,labelfont=bf,textfont=bf,justification=centering,singlelinecheck=false,skip=3pt,position=top}
\vspace{-1mm}
\renewcommand{\arraystretch}{1.05}
\begin{subtable}[b]{0.36\columnwidth}
\centering
\caption{SC design.}
\label{tab:cache_fusion}
\fontsize{8}{9.6}\selectfont
\setlength{\tabcolsep}{1pt}
\scalebox{1.0625}{%
\begin{tabular}[b]{@{}llc@{}}
\toprule
Cache & Fusion & FID$\downarrow$ \\
\midrule
Full   & Add    & 4.21 \\
Full   & Concat & 4.11 \\
Masked & Add    & 3.95 \\
\rowcolor{prdblue}
Masked & Concat & \textbf{3.84} \\
\bottomrule
\end{tabular}%
}
\end{subtable}\hfill
\begin{subtable}[b]{0.26\columnwidth}
\centering
\caption{VFM\\encoder.}
\label{tab:ablation_grid}
\fontsize{8}{9.6}\selectfont
\setlength{\tabcolsep}{1pt}
\scalebox{1.0625}{%
\begin{tabular}[b]{@{}lc@{}}
\toprule
VFM & FID$\downarrow$ \\
\midrule
MAE    & 6.09 \\
SigLIP & 4.08 \\
\rowcolor{prdblue}
DINOv2 & \textbf{3.84} \\
\bottomrule
\end{tabular}%
}
\end{subtable}\hfill
\begin{subtable}[b]{0.34\columnwidth}
\centering
\caption{Model scaling.}
\label{tab:model_size_scaling}
\fontsize{8}{9.6}\selectfont
\setlength{\tabcolsep}{1pt}
\scalebox{1.0625}{%
\begin{tabular}[b]{@{}lcc@{}}
\toprule
Model & Params & FID$\downarrow$ \\
\midrule
S  & 184M & 2.18 \\
B  & 471M & 1.49 \\
L  & 945M & 1.28 \\
\rowcolor{prdblue}
XL & 1.5B & \textbf{1.17} \\
\bottomrule
\end{tabular}%
}
\end{subtable}
\vspace{-1mm}
\end{table}

\subsection{Ablation Studies}
\label{sec:ablations}
Unless otherwise stated, ablations use the Small model trained
for 200 epochs and 256 sampling steps.

\vspace{-5mm}
\paragraph{Self Conditioning Design}
We explored two design choices for self-conditioning: whether to retain predictions at all positions or only at still-masked positions, and whether to fuse cached predictions through addition or concatenation. As shown in Table~\ref{tab:ablation_studies}\subref{tab:cache_fusion}, restricting the cache to masked positions consistently improves generation quality over using the full cache, likely by avoiding inconsistencies between cached predictions and committed tokens at unmasked positions. Concatenation outperforms addition, achieving the best FID of 3.84. We adopt masked-position caching with concatenation-based fusion in IRD.

\vspace{-3mm}
\paragraph{Choice of Representation Encoder.}
We evaluate three pretrained VFM encoders, including DINOv2~\cite{dinov2}, MAE~\cite{MAE}, and SigLIP~\cite{siglip}. As shown in Table~\ref{tab:ablation_studies}\subref{tab:ablation_grid}, DINOv2 achieves the best performance with an FID of 3.84 and we adopt it as our default representation encoder.

\vspace{-3mm}
\paragraph{Model Size Scaling.}
Table~\ref{tab:ablation_studies}\subref{tab:model_size_scaling} shows the scalability of IRD across different model sizes. With 800 training epochs, scaling from 184M to 1.5B parameters reduces FID from 2.18 to 1.17. IRD benefits from increased model capacity.

\vspace{-3mm}
\paragraph{Self-Conditioning in Image-only and Joint Modeling.}
We compare self-conditioning under two modeling settings. As shown in Table~\ref{tab:conventional_sc}, joint image-representation modeling with self-conditioning (IRD)  reduces FID from 6.18 to 3.84 and improves IS from 157.54 to 204.10. These results demonstrate the substantial benefits of incorporating semantic priors into discrete diffusion for image generation.

\noindent Additional hyperparameter studies and ablation
experiments are provided in Appendix~\ref{sec:app b}.

\newsavebox{\IRDMainTableFourBox}
\begin{table}[t]
\centering
\caption{\textbf{Self-conditioning in image-only and joint modeling.}}
\vspace{-1mm}
\label{tab:conventional_sc}
\fontsize{9.1}{10.9}\selectfont
\global\setbox\IRDMainTableFourBox=\hbox{%
\begin{tabular}{lcccc}
\toprule
Method & FID$\downarrow$ & IS$\uparrow$ & Prec.$\uparrow$ & Rec.$\uparrow$ \\
\midrule
Image-only + SC & 6.18 & 158.5 & 0.80 & 0.49 \\
\rowcolor{prdblue}
Joint + SC (IRD) & \textbf{3.84} & \textbf{204.1} & \textbf{0.83} & \textbf{0.51} \\
\bottomrule
\end{tabular}%
}
\usebox{\IRDMainTableFourBox}
\vspace{-4mm}
\end{table}

\subsection{Reconstruction Performance Analysis}

\newsavebox{\IRDMainNaturalTableBox}
\newcommand{\IRDMainWidthTable}[2]{%
\begingroup
\setlength{\tabcolsep}{0pt}%
\sbox{\IRDMainNaturalTableBox}{#2}%
\setlength{\tabcolsep}{\dimexpr(\wd\IRDMainTableFourBox-\wd\IRDMainNaturalTableBox)/#1\relax}%
#2%
\endgroup
}

We compare the reconstruction fidelity of the discrete tokens used by ReDDiT~\cite{reddit}, CubiD~\cite{cubid}, and IRD. As shown in Table~\ref{tab:reconstruction}, ReDDiT achieves an rFID of 0.59 and a PSNR of 24.45 dB using LlamaGen-f8~\cite{llamagen}, while CubiD obtains an rFID of 0.57 and a PSNR of 18.49 dB using quantized DINOv2~\cite{dinov2} representations. In contrast, SD-VAE latents adopted by IRD achieve a substantially lower rFID of 0.27 and a higher PSNR of 28.39 dB. 
These results demonstrate that IRD preserves high reconstruction fidelity, making it inherently more suitable for complex tasks such as text-to-image generation and image editing that requires fine-grained detail preservation.

\begin{table}[!t]
\centering
\caption{\textbf{Reconstruction fidelity comparison.} DINOv2 and SD-VAE latents are quantized into discrete tokens.}
\vspace{-1mm}
\label{tab:reconstruction}
\fontsize{9.1}{10.9}\selectfont
\IRDMainWidthTable{8}{%
\begin{tabular}{lccc}
\toprule
Method & Tokenizer & rFID$\downarrow$ & PSNR$\uparrow$ \\
\midrule
ReDDiT~\cite{reddit} & LlamaGen-f8~\cite{llamagen} & 0.59 & 24.45 \\
CubiD~\cite{cubid} & DINOv2~\cite{dinov2} & 0.57 & 18.49 \\
\rowcolor{prdblue}
IRD (Ours) & SD-VAE~\cite{ldm} & \textbf{0.27} & \textbf{28.39} \\
\bottomrule
\end{tabular}%
}
\vspace{-1mm}
\end{table}

\subsection{Computational Complexity Analysis}
\label{sec:complexity}

During training, self-conditioning requires an additional
gradient-free forward pass with probability
$p_{\mathrm{sc}}=0.5$.
For Small model, this increases training
computation from 362.65 to 428.23 GFLOPs per image
(+18.08\%).
In contrast, inference reuses predictions from previous
denoising steps without additional Transformer forward
passes.
To assess performance under a comparable training compute
budget, we evaluate small model of IRD at different training epochs,
as shown in Table~\ref{tab:training_cost}.
At 677 epochs, IRD consumes same total
training FLOPs with vanilla joint modeling trained for
800 epochs, achieving an FID of 2.21.
Extending training to 800 epochs further improves
FID to 2.18, a difference of only 0.03.
These results demonstrate that IRD maintains strong
generation quality under a comparable training
compute budget.
Analysis of inference complexity and sampling
efficiency is provided in Appendix~\ref{sec:app b}.

\begin{table}[t]
\centering
\caption{\textbf{Training cost and generation quality.}
Comparison on ImageNet $256\times256$ using the Small model.
GFLOPs include forward and backward computation per image.
Compute is normalized to vanilla joint modeling trained
for 800 epochs.}
\vspace{-1mm}
\label{tab:training_cost}
\fontsize{9.1}{10.9}\selectfont
\IRDMainWidthTable{10}{%
\begin{tabular}{lcccc}
\toprule
Method & Epochs & GFLOPs
       & Compute & FID$\downarrow$ \\
\midrule
Vanilla Joint & 800 & 362.65 & 1.00$\times$ & 7.49 \\
\rowcolor{prdblue}
IRD & 677 & 428.23 & 1.00$\times$ & \textbf{2.21} \\
\rowcolor{prdblue}
IRD & 800 & 428.23 & 1.18$\times$ & \textbf{2.18} \\
\bottomrule
\end{tabular}%
}
\vspace{-4mm}
\end{table}

\vspace{-1mm}
\section{Conclusion}


In this work, we present Intact Semantic Representation-Guided Discrete Diffusion (IRD), which jointly models semantic representations and reconstruction-oriented image latents to leverage semantic priors while preserving high reconstruction fidelity. 
We identify incomplete propagation of early semantic predictions under progressive unmasking as a key bottleneck, and address it with a dedicated self-conditioning mechanism that reuses previous steps' predictions for intact semantic guidance. 
Experiments demonstrate that IRD effectively leverages semantic representations, achieving state-of-the-art generation quality among discrete diffusion methods and advancing discrete visual generation toward unified multimodal modeling.

{
    \small
    \bibliographystyle{ieeenat_fullname}
    \bibliography{main}
}

\clearpage
\maketitlesupplementary

\appendix

\section{Additional Implementation Details}

\subsection{Diffusion Model Configuration}

We use a standard Transformer with bidirectional attention as the backbone of IRD, with four model scales ranging from IRD-S (184M parameters) to IRD-XL (1.5B parameters). For latent construction, SD-VAE~\cite{ldm, vavae} (implemented in LightningDiT~\cite{vavae}) encodes images into 32-channel latents with \(16\times\) spatial downsampling, while SemVAE~\cite{SFD} compresses features extracted by DINOv2-B~\cite{dinov2} into 16-channel semantic representations. We quantize the two latents separately using 64 discrete levels through Dimension-wise Quantization~\cite{tokenbridge}, then concatenate the resulting tokens along the channel dimension to form a joint token tensor of shape \(16\times16\times48\) for each \(256\times256\) image.

All variants are trained on ImageNet-1K~\cite{imagenet} for 800 epochs using AdamW, with a base learning rate of \(5\times10^{-5}\) and a 100-epoch warmup. We use batch sizes of 1024 for IRD-S/B and 2048 for IRD-L/XL. During sampling, we use a random unmasking order and a temperature of 1.0. Following MaskGIT~\cite{maskgit}, we determine the number of tokens to unmask at each step using a cosine schedule. The sampling steps and classifier-free guidance (CFG)~\cite{cfg} scales are adjusted across model sizes, as detailed in Table~\ref{tab:diffusion_config}.

\newsavebox{\IRDSuppConfigTableBox}
\begin{table*}[t]
\centering
\caption{\textbf{Model configurations and hyperparameter settings across different model scales.}}
\label{tab:diffusion_config}
\fontsize{9.1}{11}\selectfont
\renewcommand{\arraystretch}{1.12}
\setlength{\tabcolsep}{14pt}
\global\setbox\IRDSuppConfigTableBox=\hbox{%
\begin{tabular}{@{}lcccc@{}}
\toprule
\textbf{Model} & IRD-S & IRD-B & IRD-L & IRD-XL \\
\midrule
\multicolumn{5}{@{}l}{\textbf{Architecture}} \\
Trainable parameters & 184M & 471M & 945M & 1.5B \\
Input & $16\times16\times48$ & $16\times16\times48$ & $16\times16\times48$ & $16\times16\times48$ \\
Layers & 24 & 28 & 32 & 32 \\
Hidden dim. & 768 & 1152 & 1536 & 1920 \\
Num. heads & 12 & 16 & 16 & 16 \\
\midrule
\multicolumn{5}{@{}l}{\textbf{Training}} \\
Batch size & 1024 & 1024 & 2048 & 2048 \\
Optimizer & AdamW & AdamW & AdamW & AdamW \\
$(\beta_1,\beta_2)$ & $(0.9,0.95)$ & $(0.9,0.95)$ & $(0.9,0.95)$ & $(0.9,0.95)$ \\
Base lr & $5\times10^{-5}$ & $5\times10^{-5}$ & $5\times10^{-5}$ & $5\times10^{-5}$ \\
Warmup Epochs & 100 & 100 & 100 & 100 \\

\midrule
\multicolumn{5}{@{}l}{\textbf{Sampling}} \\
Sampler order & Random & Random & Random & Random \\
Mask schedule & Cosine & Cosine & Cosine & Cosine \\
Temperature & 1.0 & 1.0 & 1.0 & 1.0 \\
Sampling steps & 256 & 200 & 256 & 325 \\
CFG scale & 1.6 & 1.2 & 1.1 & 1.05 \\
\bottomrule
\end{tabular}%
}
\usebox{\IRDSuppConfigTableBox}
\end{table*}

\vspace{1mm}
\subsection{Self-Conditioning Details}

As described in the main text Section~3.2, self-conditioning reuses intermediate predictions from previous denoising steps to preserve information discarded by progressive unmasking. At sampling step $t$, we construct the cache from the full categorical probability distributions predicted at step $t+1$, retaining only predictions at still-masked positions:
\begin{equation}
\widetilde{\mathbf{P}}_t
=
\mathbf{M}_t\odot\hat{\mathbf{P}}_{\,t+1}
\in [0,1]^{N\times C\times L}.
\end{equation}
Here, $N$ denotes the number of spatial tokens, $C=48$ is the number of latent channels, and $L=64$ is the number of quantization bins per channel.
We flatten the channel and category dimensions of the cache into $\widetilde{\mathbf{p}}_t\in[0,1]^{N\times CL}$. Following Eq.~(6) in main text, current masked state $\mathbf{x}_t$ and flattened cache predictions $\widetilde{\mathbf{p}}_t$ are projected independently into the Transformer hidden space and then fused. Specifically, for each spatial position, $\mathbf{W}_{\mathrm{in}}\in\mathbb{R}^{D\times C}$ projects the current state, while $\mathbf{W}_{\mathrm{sc}}\in\mathbb{R}^{D\times CL}$ projects the flattened cache. Both projections produce $D$-dimensional features, which are concatenated into a $2D$-dimensional vector and mapped back to $D$ dimensions by the fusion projection $\mathbf{W}_f\in\mathbb{R}^{D\times 2D}$. Consequently, the fused features have a shape of $\mathbf{h}_t\in\mathbb{R}^{N\times D}$, where $D$ denotes the Transformer hidden dimension. We initialize $\mathbf{W}_{\mathrm{sc}}=\mathbf{0}$ and $\mathbf{W}_f=\left[\mathbf{I}_D\;\mathbf{I}_D\right]$, so that the initial fused features equal the projected current-state features. This initialization allows the model to progressively learn to incorporate cached predictions without altering the initial input features.

\section{Additional Experimental Results}
\label{sec:app b}

\subsection{Additional Ablation Studies}
\paragraph{Effect of Soft Predictions in Self-Conditioning.}
As described in Section~3.2 of the main text, our self-conditioning cache retains full categorical probability distributions, preserving the model's predictive uncertainty over alternative categories. To validate this design choice, we compare soft probability distributions with hard tokens obtained via argmax like committed tokens. As shown in Table~\ref{tab:soft_vs_hard_cache}, using soft predictions achieves better generation quality, reducing FID from 3.93 to 3.84 and improving IS from 200.5 to 204.1. This result confirms the benefit of preserving the full predictive distributions for subsequent denoising steps.

\begin{table}[t]
\centering
\caption{\textbf{Effect of soft predictions in self-conditioning.}
We compare caching soft probability distributions with hard tokens for IRD-S at 200 training epochs.}
\label{tab:soft_vs_hard_cache}
\fontsize{9.1}{11}\selectfont
\setlength{\tabcolsep}{3pt}
\begin{tabular*}{200pt}{@{\extracolsep{\fill}}lcc@{}}
\toprule
Cache Type & FID $\downarrow$ & IS $\uparrow$ \\
\midrule
Hard Tokens & 3.93 & 200.5 \\
Soft Probabilities & \textbf{3.84} & \textbf{204.1} \\
\bottomrule
\end{tabular*}
\end{table}

\paragraph{Mask-Ratio Sampling Strategy.}
As described in main text Section~3.3, we adopt a mixture of truncated Gaussian and cosine sampling to emphasize high masking ratios while covering lower masking ratios. For cosine sampling, we sample $u\sim\mathcal{U}(0,1)$ and
compute the masking ratio as $r=\cos(\pi u/2)$. We compare it with Gaussian-only sampling following CubiD~\cite{cubid}, using different proportions of cosine sampling. As shown in Table~\ref{tab:mask_ratio}, incorporating a 5\% cosine component achieves the best results, reducing FID from 4.05 to 3.84 and raising IS from 202.0 to 204.1. Increasing the cosine proportion to 10\% leads to worse performance. These results support the effectiveness of combining high-mask-focused Gaussian sampling with a small proportion of cosine sampling.

\begin{table}[t]
    \centering
    \caption{\textbf{Effect of mask-ratio sampling strategies.}
    Results are reported for IRD-S at 200 training epochs.}
    \label{tab:mask_ratio}
    \fontsize{9.1}{11}\selectfont
\setlength{\tabcolsep}{3pt}
\begin{tabular*}{200pt}{@{\extracolsep{\fill}}cccc@{}}
        \toprule
        Truncated Gaussian & Cosine & FID $\downarrow$ & IS $\uparrow$ \\
        \midrule
        100\% & 0\%  & 4.05 & 202.0 \\
        95\%  & 5\%  & \textbf{3.84} & \textbf{204.1} \\
        90\%  & 10\% & 3.95 & 201.3 \\
        \bottomrule
    \end{tabular*}
\end{table}

\paragraph{Effect of Semantic Loss Weight.}
IRD jointly models image latents and semantic representations. We balance their prediction losses using a semantic loss weight $\beta$:
\begin{equation}
\mathcal{L}
=
\mathcal{L}_{\mathrm{tex}}
+
\beta\mathcal{L}_{\mathrm{sem}},
\end{equation}
where $\mathcal{L}_{\mathrm{tex}}$ and $\mathcal{L}_{\mathrm{sem}}$ sum the masked negative log-likelihoods over image and semantic channels, respectively, and are both normalized by the total number of masked scalars. As shown in Table~\ref{tab:sem_loss_weight}, $\beta=0.5$ and $\beta=1.0$ yield similar FIDs of 3.91 and 3.84, while larger weights progressively degrade generation quality. These results suggest that excessive emphasis on semantic prediction can compromise image generation. We therefore set $\beta=1.0$ by default.

\begin{table}[t]
\centering
\caption{\textbf{Effect of semantic loss weight.} Results are
reported for IRD-S at 200 training epochs.}
\label{tab:sem_loss_weight}
\fontsize{9.1}{11}\selectfont
\setlength{\tabcolsep}{3pt}
\begin{tabular*}{200pt}{@{\extracolsep{\fill}}lcccc@{}}
\toprule
Weight $\beta$  & 0.5 & 1.0 & 2.0 & 4.0 \\
\midrule
FID$\downarrow$  & 3.91 & \textbf{3.84} & 4.33 & 5.86 \\
\bottomrule
\end{tabular*}
\vspace{-2mm}
\end{table}

\subsection{Generation Results Across Model Scales}
\label{sec:supp_model_results}
Table~\ref{tab:ird_full_results} reports the complete generation results of all four IRD variants on ImageNet $256\times256$, with and without classifier-free guidance. The consistent performance improvements across model scales demonstrate the strong scalability of IRD.

\begin{table*}[t]
\centering
\caption{\textbf{Generation results of IRD across model scales.} All models are trained on ImageNet $256\times256$ for 800 epochs.}
\label{tab:ird_full_results}
\fontsize{9.1}{11}\selectfont
\renewcommand{\arraystretch}{1.12}
\setlength{\tabcolsep}{4pt}
\begin{tabular*}{\wd\IRDSuppConfigTableBox}{@{\extracolsep{\fill}}lcccccccccc@{}}
\toprule
\multirow[c]{2}{*}[-0.8ex]{Method}
& \multirow[c]{2}{*}[-0.8ex]{\#Params}
& \multirow[c]{2}{*}[-0.8ex]{Epochs}
& \multicolumn{4}{c}{Generation@256 w/o guidance}
& \multicolumn{4}{c}{Generation@256 w/ guidance} \\
\cmidrule(lr){4-7}\cmidrule(lr){8-11}
& & & gFID$\downarrow$ & IS$\uparrow$ & Prec.$\uparrow$ & Rec.$\uparrow$
& gFID$\downarrow$ & IS$\uparrow$ & Prec.$\uparrow$ & Rec.$\uparrow$ \\
\midrule
IRD-S  & 184M & 800 & 2.18 & 239.2 & 0.81   & 0.59   & 2.16 & 245.4  & 0.81 & 0.58 \\
IRD-B  & 471M & 800 & 1.49 & 249.8 & 0.79 & 0.63 & 1.49 & 252.8 & 0.79 & 0.64 \\
IRD-L  & 945M & 800 & 1.28 & 260.6 & 0.77 & 0.66 & 1.27 & 261.7 & 0.77 & 0.67 \\
IRD-XL & 1.5B & 800 & 1.17 & 272.3 & 0.76 & 0.68 & 1.17 & 272.6 & 0.76 & 0.68 \\
\bottomrule
\end{tabular*}
\end{table*}

\subsection{Inference Complexity Analysis}
\paragraph{Inference Computational Cost.}
IRD introduces additional computation through joint image--representation modeling and self-conditioning. First, semantic representations are concatenated with image latents along the channel dimension, leaving the Transformer sequence length and backbone unchanged. The additional computation is limited to the input projection and prediction head. Second, self-conditioning introduces two lightweight linear projections to integrate cached predictions with the current masked state, without adding Transformer blocks or requiring additional forward passes during inference.

Table~\ref{tab:complexity} compares the computational
cost and generation quality on ImageNet $256\times256$.
Compared with image-only modeling, joint modeling
increases GFLOPs by only 0.67\%.
Adding self-conditioning incurs a further 1.50\%
increase in GFLOPs while substantially improving
FID from 7.49 to 2.18.
These results demonstrate that IRD substantially
improves generation quality with modest additional
inference computation.

\begin{table}[t]
\centering
\caption{\textbf{Inference computational cost and generation quality.} Comparison on ImageNet $256\times256$ using IRD-S for 800 epochs. GFLOPs are measured per image and sampling step.}
\label{tab:complexity}
\fontsize{9.1}{11}\selectfont
\setlength{\tabcolsep}{3pt}
\begin{tabular*}{200pt}{@{\extracolsep{\fill}}lccc@{}}
\toprule
Method & \#Params (M)$\downarrow$
       & GFLOPs$\downarrow$
       & FID$\downarrow$ \\
\midrule
Image-only       & 178.88 & 120.08 & 8.17 \\
Joint Modeling   & 180.46 & 120.89 & 7.49 \\
IRD              & 184.00 & 122.70 & \textbf{2.18} \\
\bottomrule
\end{tabular*}
\end{table}

\vspace{-2mm}
\paragraph{Sampling Efficiency.}
Discrete diffusion has attracted growing interest in both language modeling and visual generation~\cite{SEDD,gong2025scaling,arriola2025block,reddit,cubid}. Unlike autoregressive (AR) models that generate tokens sequentially, discrete diffusion predicts multiple masked tokens in parallel at each denoising step, offering potential advantages in sampling efficiency.
We compare IRD with established autoregressive image generation models in terms of sampling speed. All methods are benchmarked on a single NVIDIA A100 GPU using FP16. 
Since IRD does not use KV-cache, we also disable KV-cache for the autoregressive (AR) baselines for a relatively fair comparison.
As shown in Table~\ref{tab:sampling_efficiency}, IRD-XL achieves a throughput of 0.55 images/sec, matching RAR-XXL~\cite{RAR} while delivering better generation quality (gFID 1.17 vs. 1.48). It is also 7.9$\times$ faster than LlamaGen~\cite{llamagen}, with a substantially lower gFID (1.17 vs. 2.18). Compared with the state-of-the-art AR model BAR-L~\cite{bar}, IRD-XL achieves 1.22$\times$ higher throughput. 
Moreover, inference acceleration techniques for discrete diffusion remain less developed than those for AR models, leaving considerable room for improving sampling throughput.
\begin{table}[t]
    \centering
    \small
    \caption{\textbf{Sampling throughput and generation quality.}
    All methods are benchmarked on a single A100 GPU using FP16. KV-cache is disabled for the autoregressive models.}
    \label{tab:sampling_efficiency}
    \fontsize{9.1}{11}\selectfont
\setlength{\tabcolsep}{3pt}
\begin{tabular*}{200pt}{@{\extracolsep{\fill}}lccc@{}}
        \toprule
        Method & \#Params & gFID $\downarrow$ &  images/sec $\uparrow$ \\
        \midrule
        LlamaGen~\cite{llamagen} & 3.1B & 2.18 & 0.07 \\
        RAR-XXL~\cite{RAR} & 1.5B & 1.48 & 0.55 \\
        BAR-L~\cite{bar} & 1.1B & 0.99 & 0.45 \\
        \midrule
        IRD-XL (Ours) & 1.5B & 1.17 & \textbf{0.55} \\
        \bottomrule
    \end{tabular*}
    \vspace{-2mm}
\end{table}

\section{Limitation and Future Work}
IRD currently focuses on image generation, with experiments conducted on class-conditional ImageNet. Several promising directions remain to be explored. 
First, designing coordinated denoising schedules for image latents and semantic representations is an important direction. Denoising semantic representations ahead of image latents could provide early semantic guidance for image refinement, following the coarse-to-fine nature of diffusion models.
Second, extending discrete diffusion to unified image--text generation offers a promising direction. This would generalize IRD's two key ideas to multimodal generation:  incorporating pretrained text embeddings from external encoders, such as Qwen3-Embedding~\cite{qwen3embedding}, to guide text generation; and preserving and reusing intermediate predictions across image and text tokens to enable intact cross-modal guidance throughout the denoising process.

\section{More Visualization Results}
\begin{figure}[!ht]
\centering
\includegraphics[width=0.49\textwidth,trim=18.75bp 0 18.75bp 0,clip]{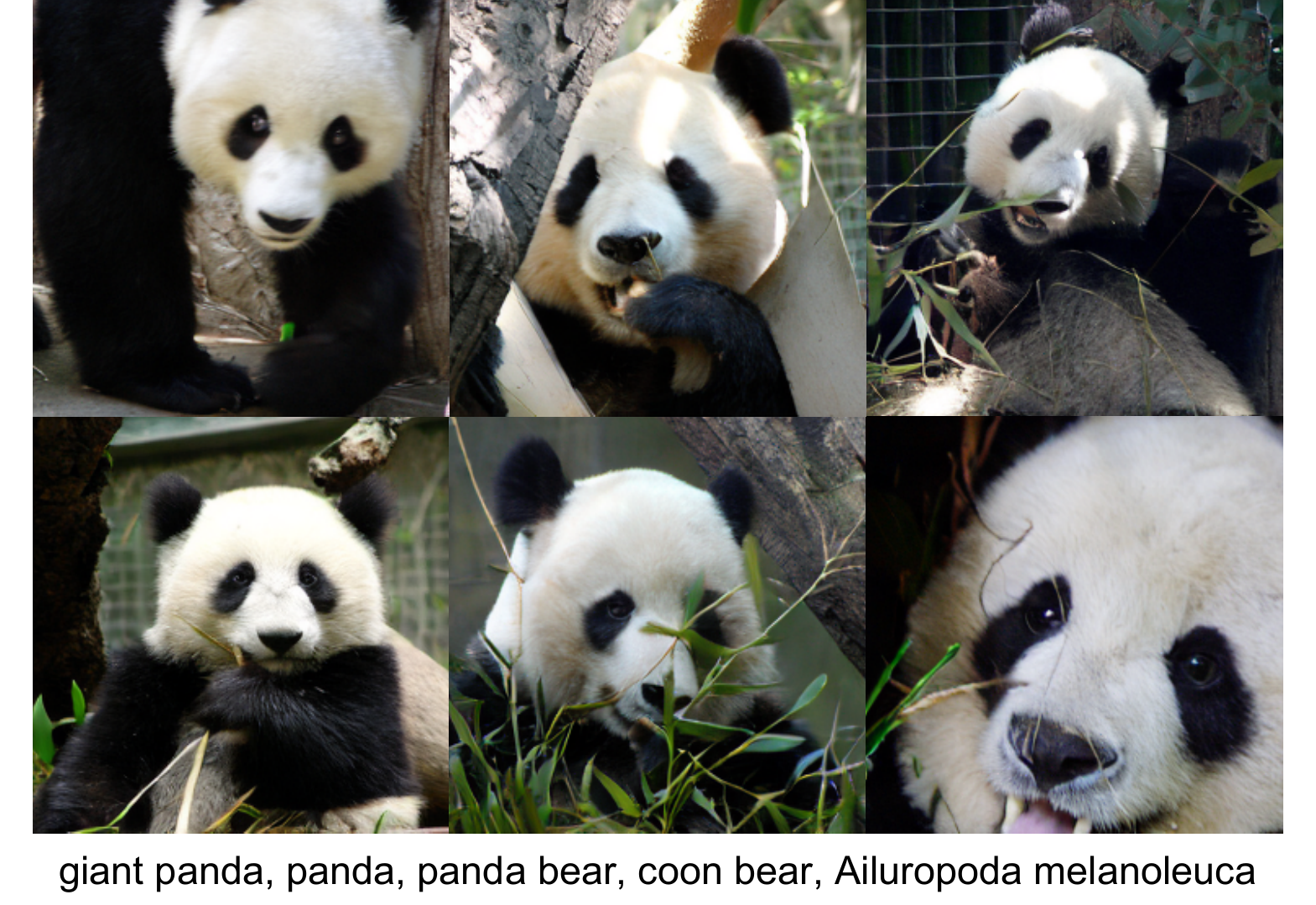}%
\hspace{4pt}%
\includegraphics[width=0.49\textwidth,trim=18.75bp 0 18.75bp 0,clip]{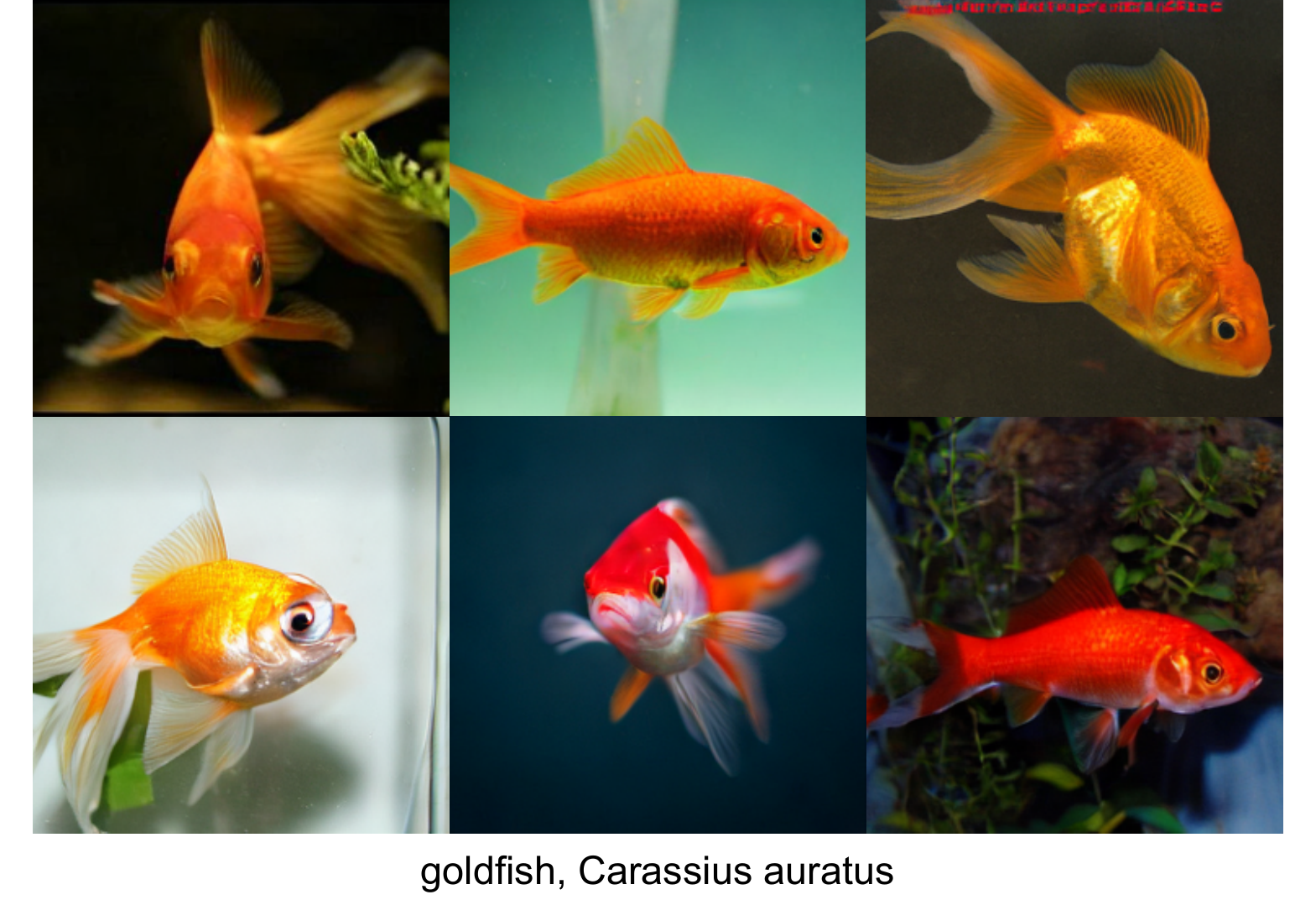}\par\vspace{4pt}
\includegraphics[width=0.49\textwidth,trim=18.75bp 0 18.75bp 0,clip]{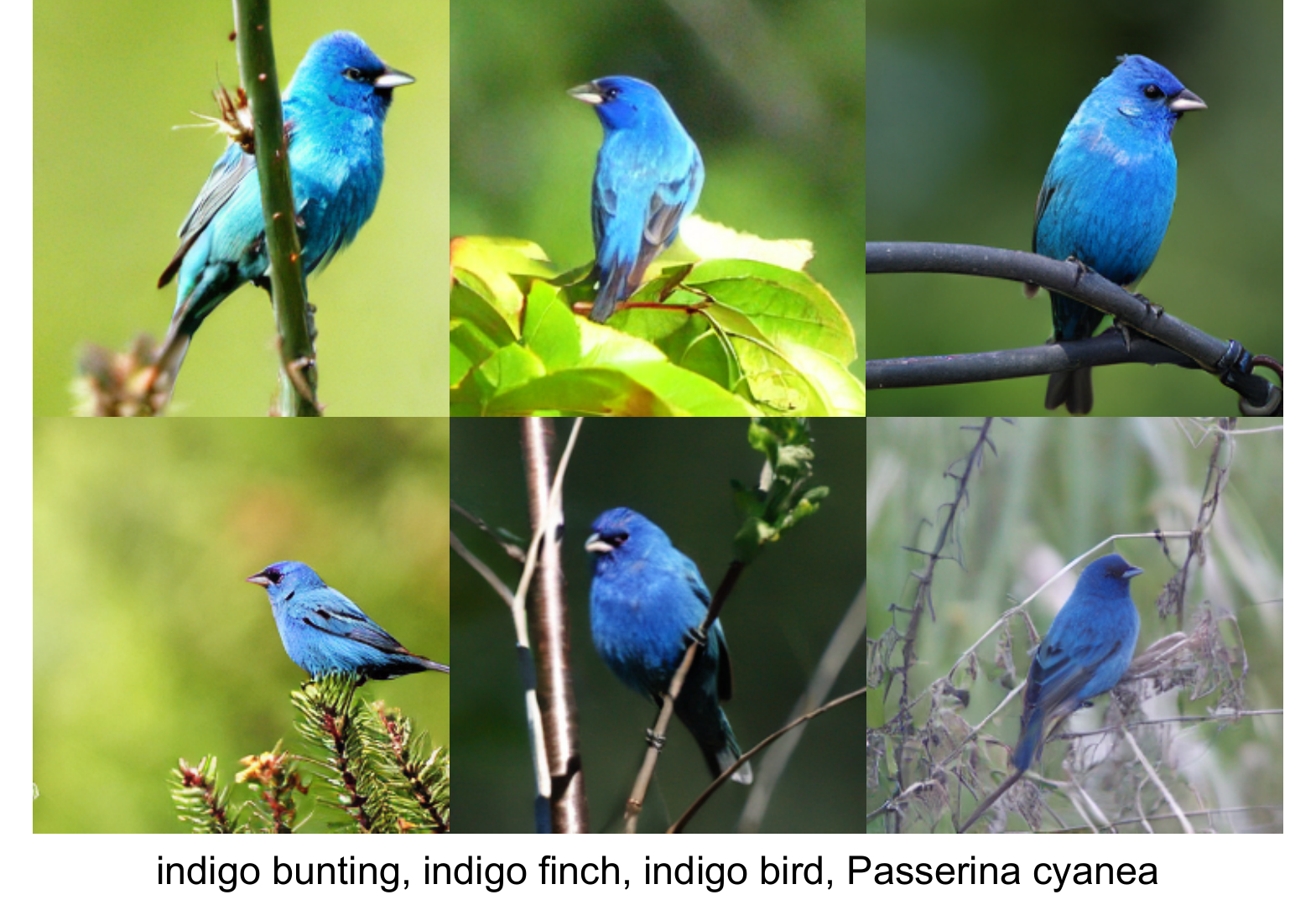}%
\hspace{4pt}%
\includegraphics[width=0.49\textwidth,trim=18.75bp 0 18.75bp 0,clip]{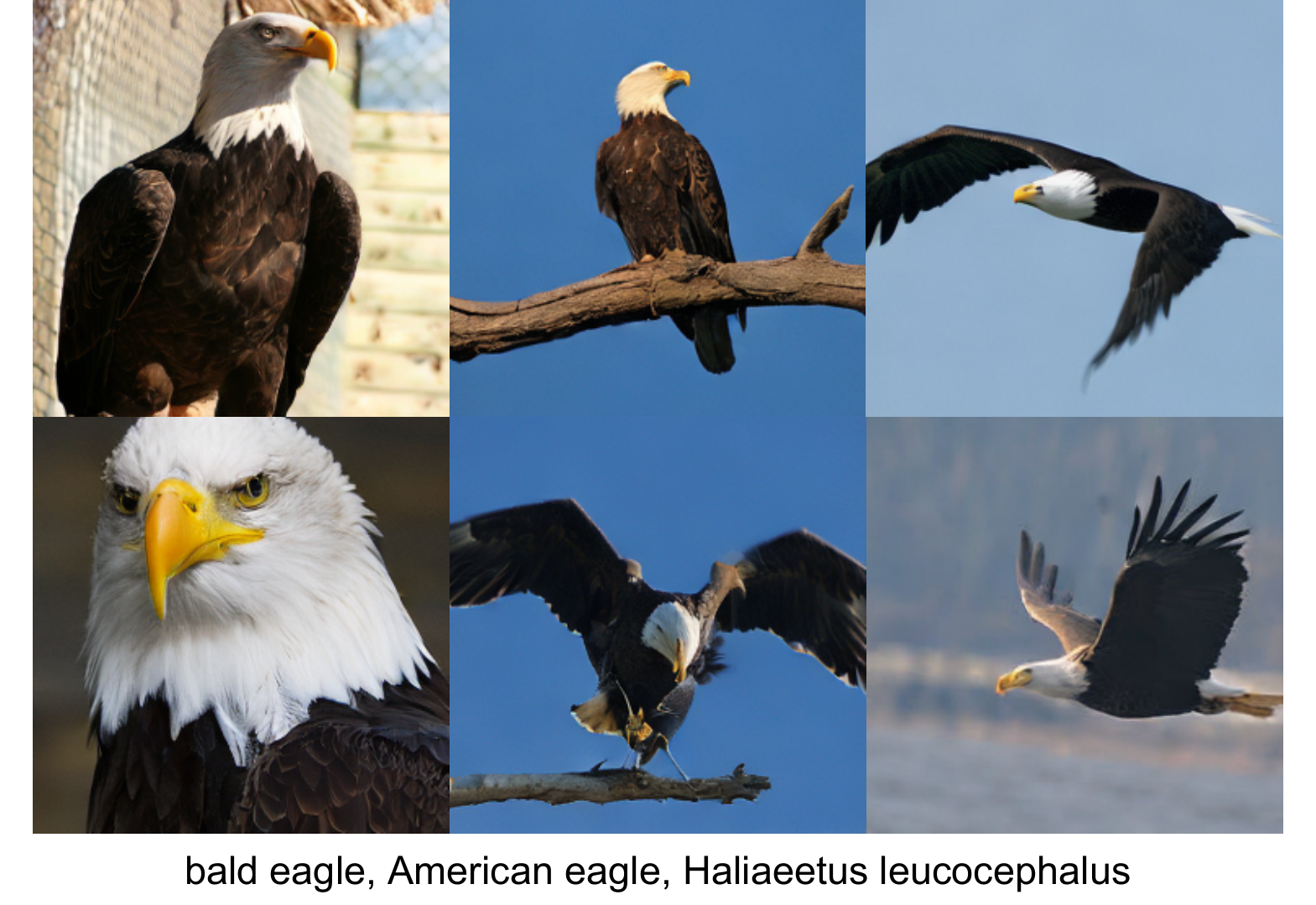}\par\vspace{4pt}
\includegraphics[width=0.49\textwidth,trim=18.75bp 0 18.75bp 0,clip]{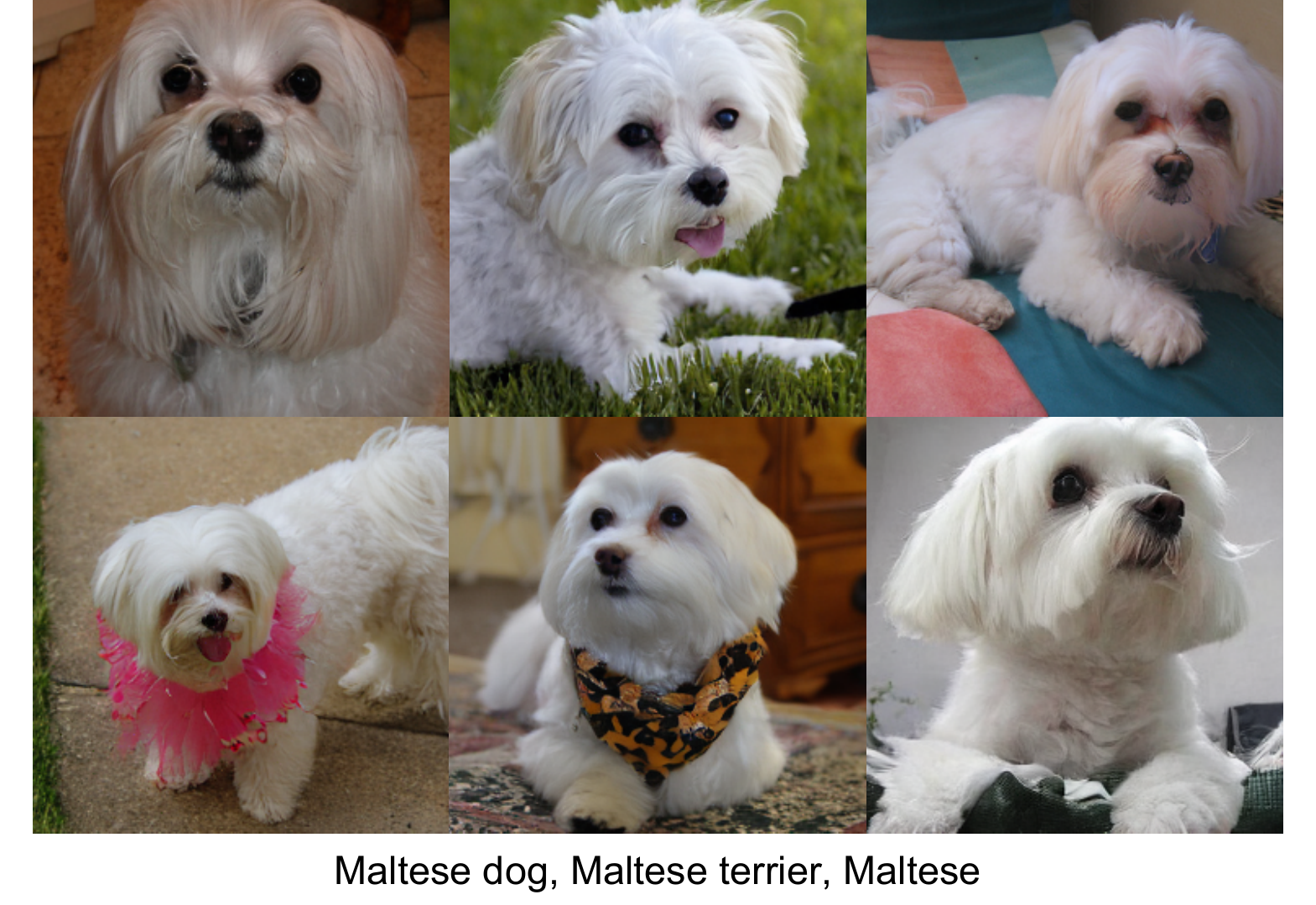}%
\hspace{4pt}%
\includegraphics[width=0.49\textwidth,trim=18.75bp 0 18.75bp 0,clip]{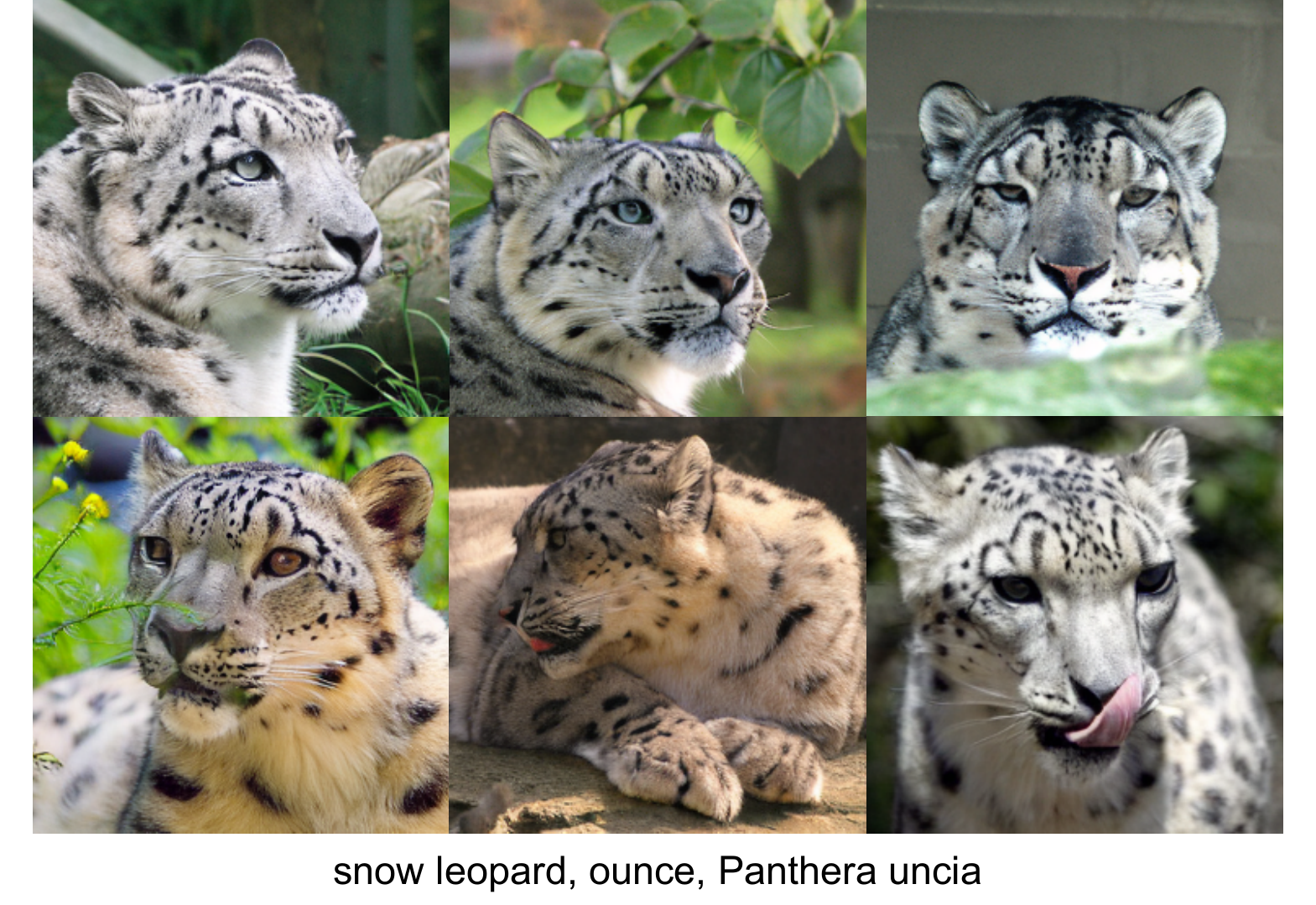}
\caption{\textbf{Class-conditional samples generated by IRD-XL on ImageNet $256\times256$.}}
\label{fig:supp_samples_1}
\end{figure}

\begin{figure}[!ht]
\centering
\includegraphics[width=0.49\textwidth,trim=18.75bp 0 18.75bp 0,clip]{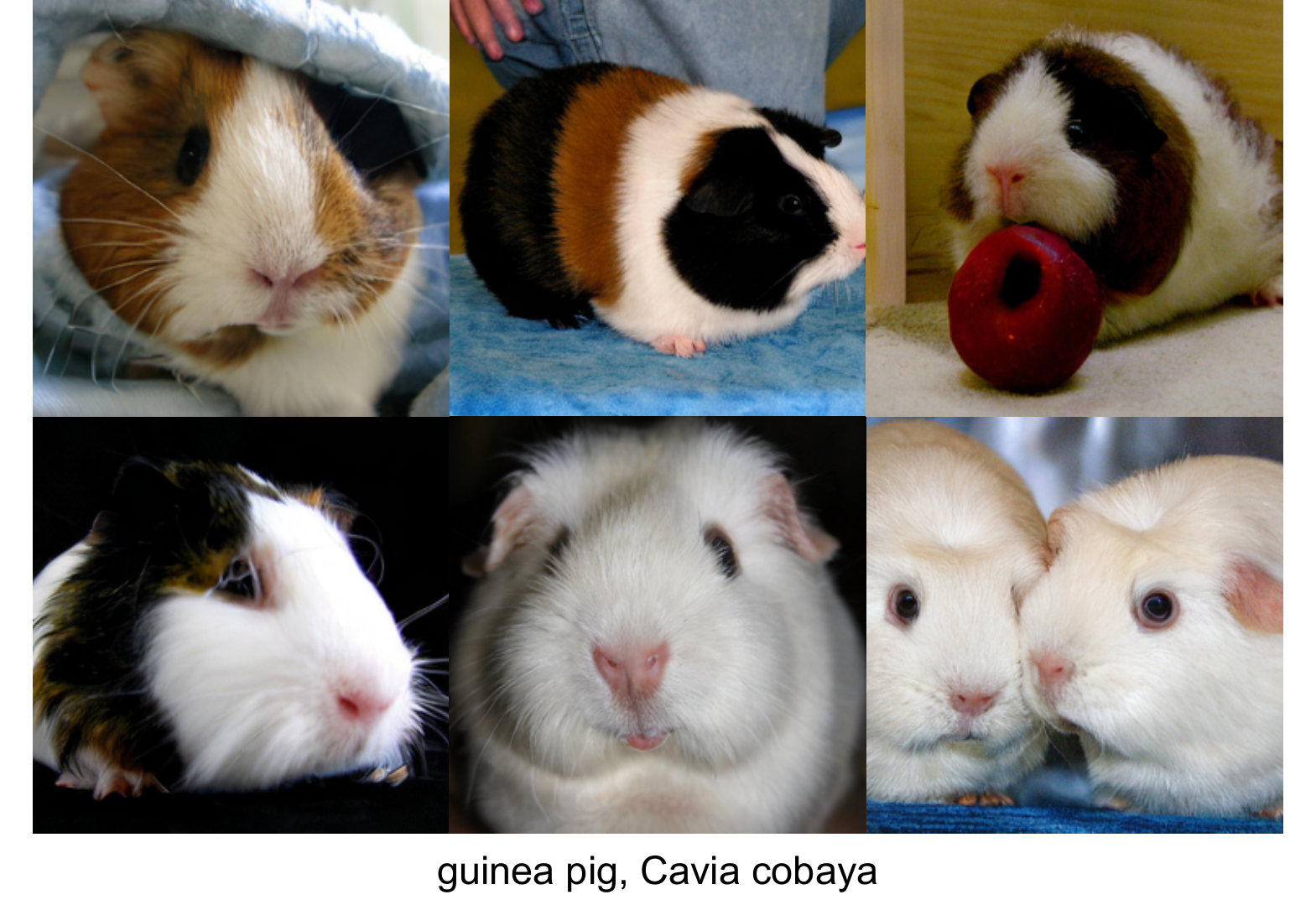}%
\hspace{4pt}%
\includegraphics[width=0.49\textwidth,trim=18.75bp 0 18.75bp 0,clip]{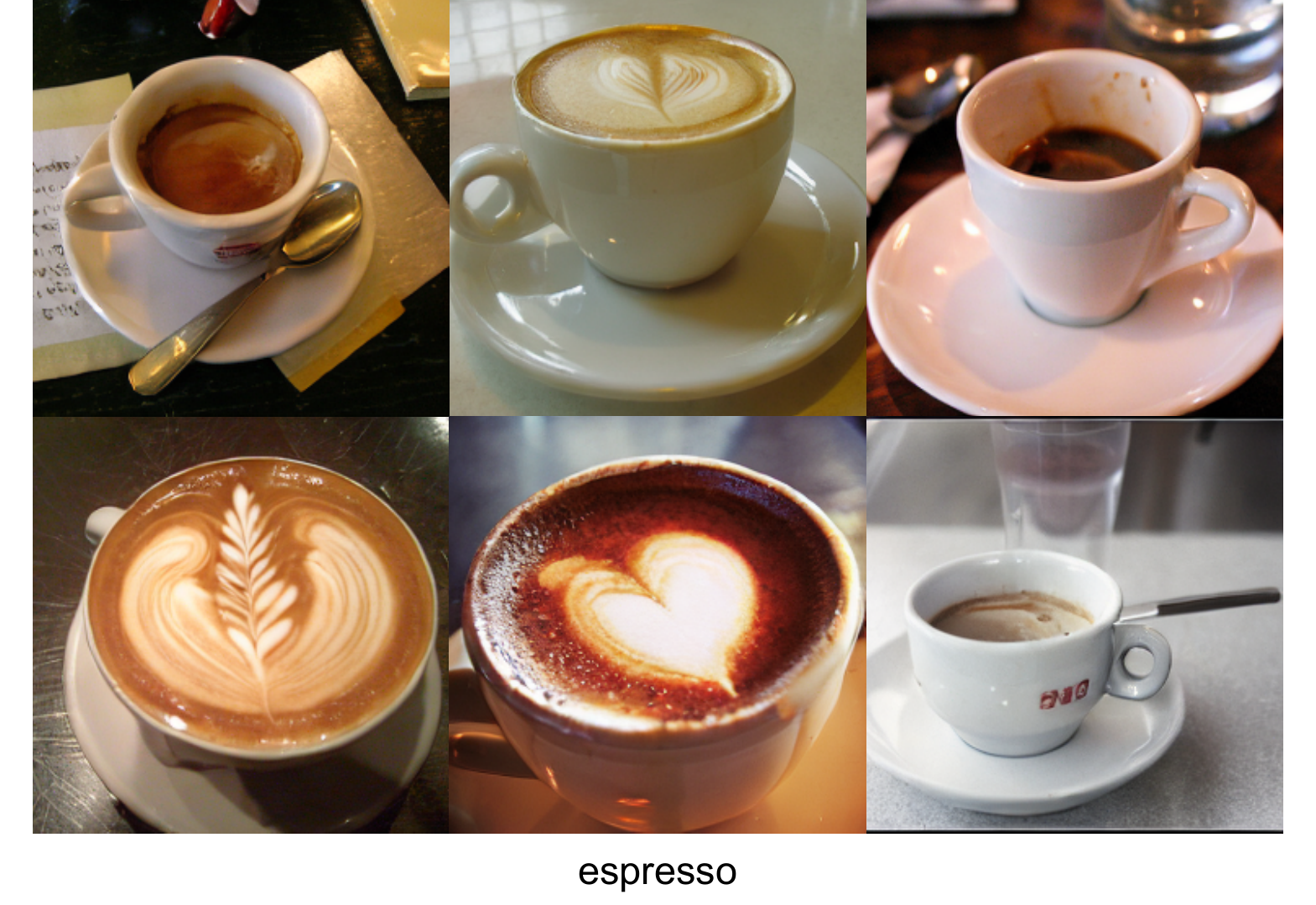}\par\vspace{4pt}
\includegraphics[width=0.49\textwidth,trim=18.75bp 0 18.75bp 0,clip]{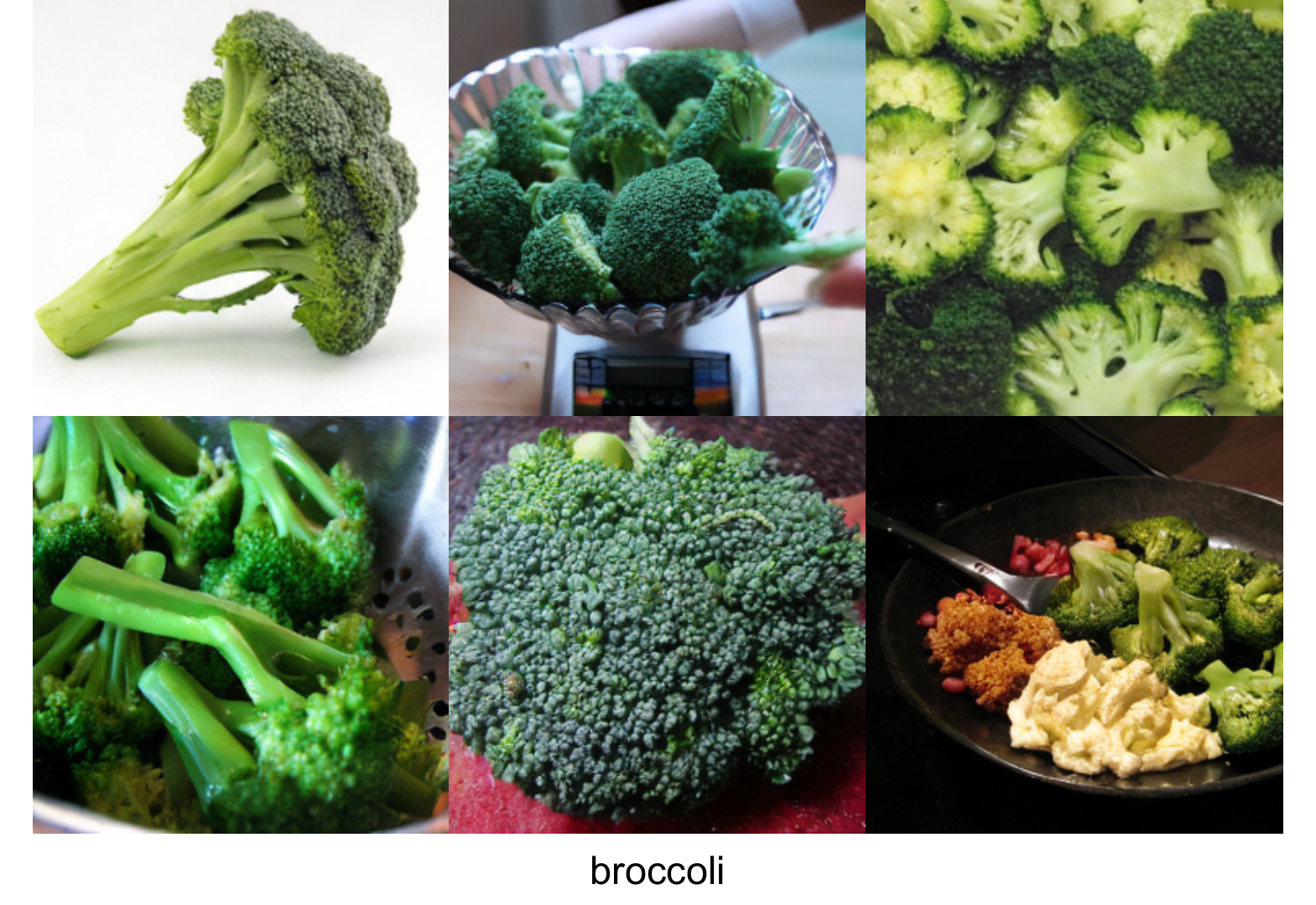}%
\hspace{4pt}%
\includegraphics[width=0.49\textwidth,trim=18.75bp 0 18.75bp 0,clip]{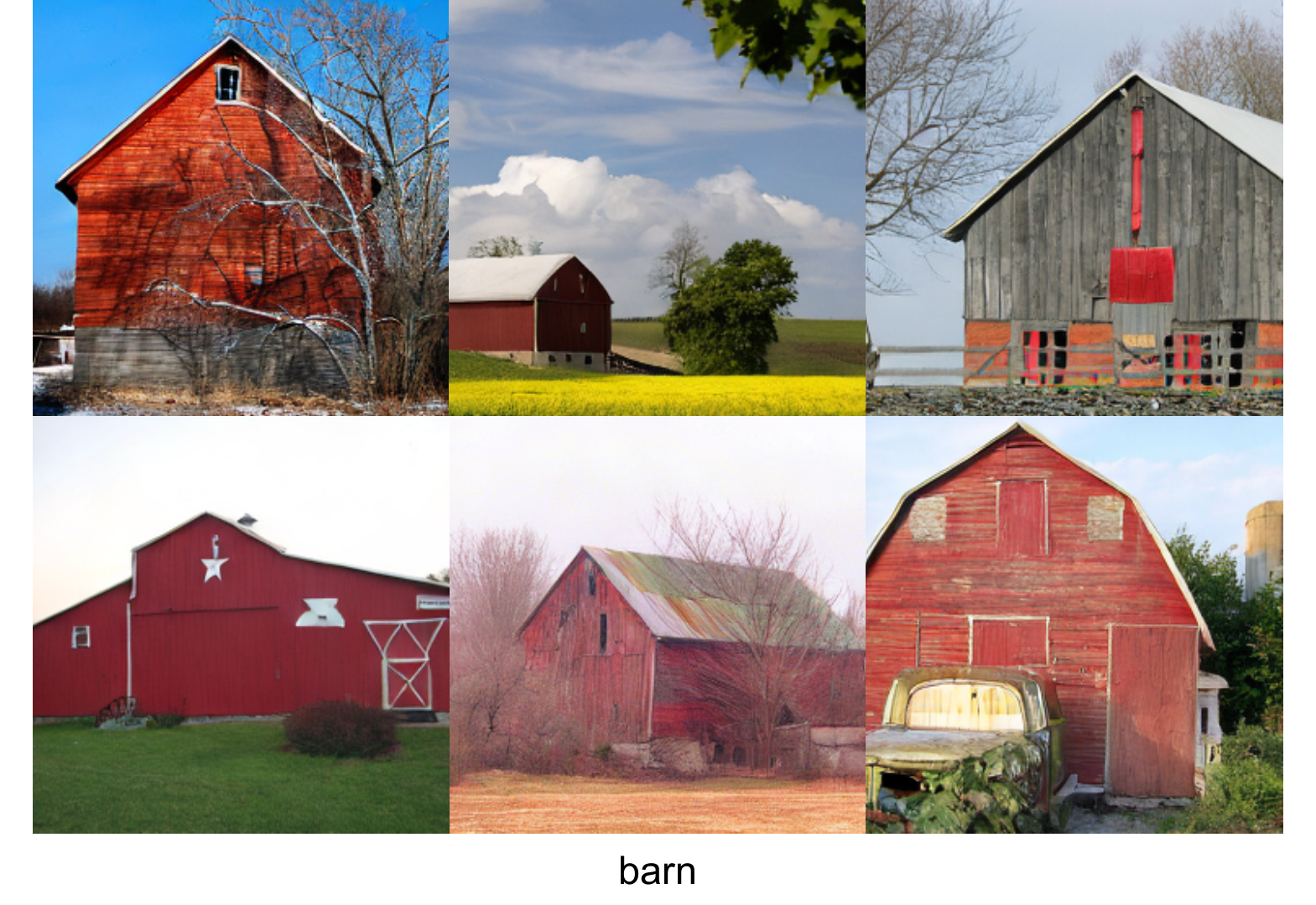}\par\vspace{4pt}
\includegraphics[width=0.49\textwidth,trim=18.75bp 0 18.75bp 0,clip]{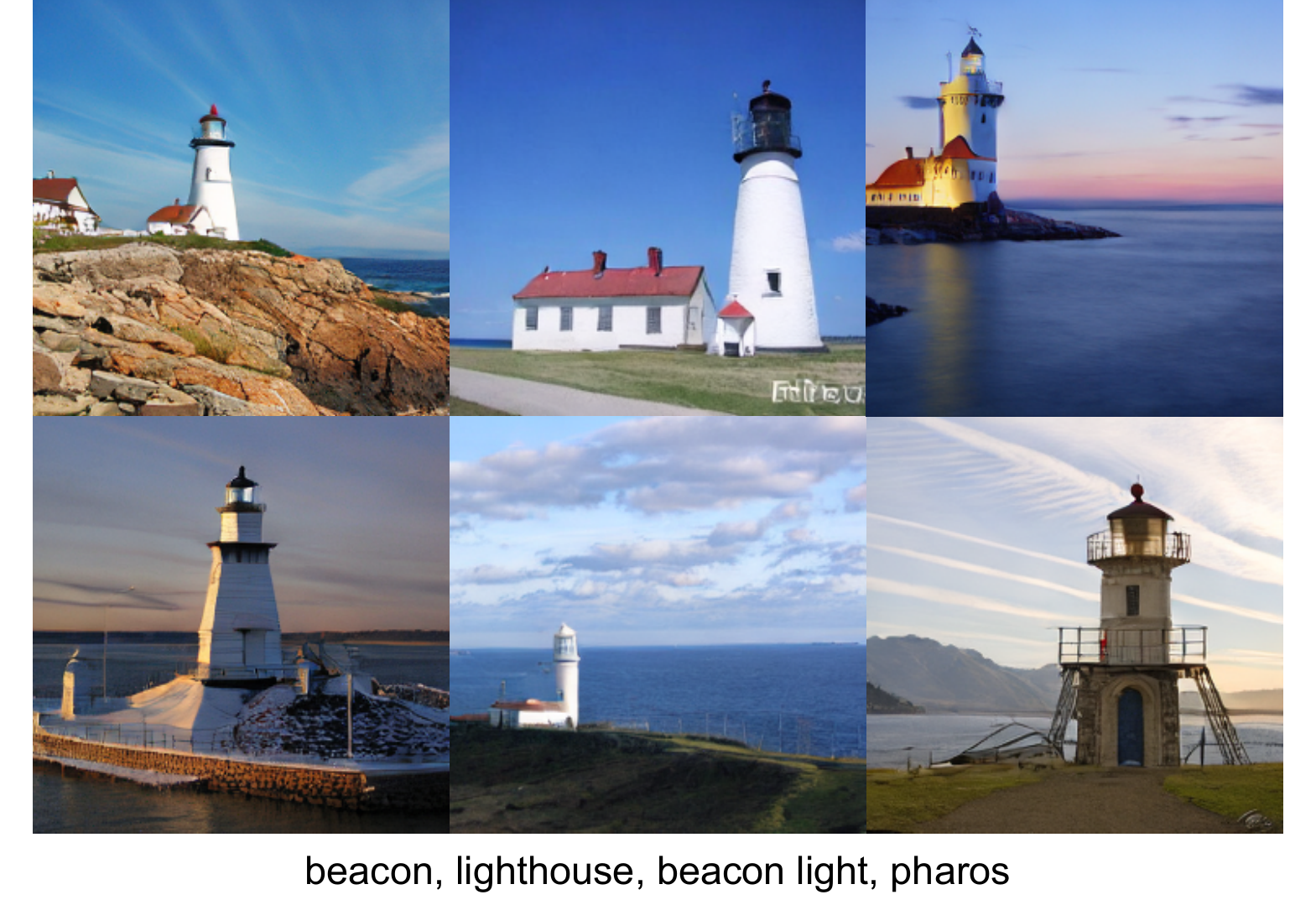}%
\hspace{4pt}%
\includegraphics[width=0.49\textwidth,trim=18.75bp 0 18.75bp 0,clip]{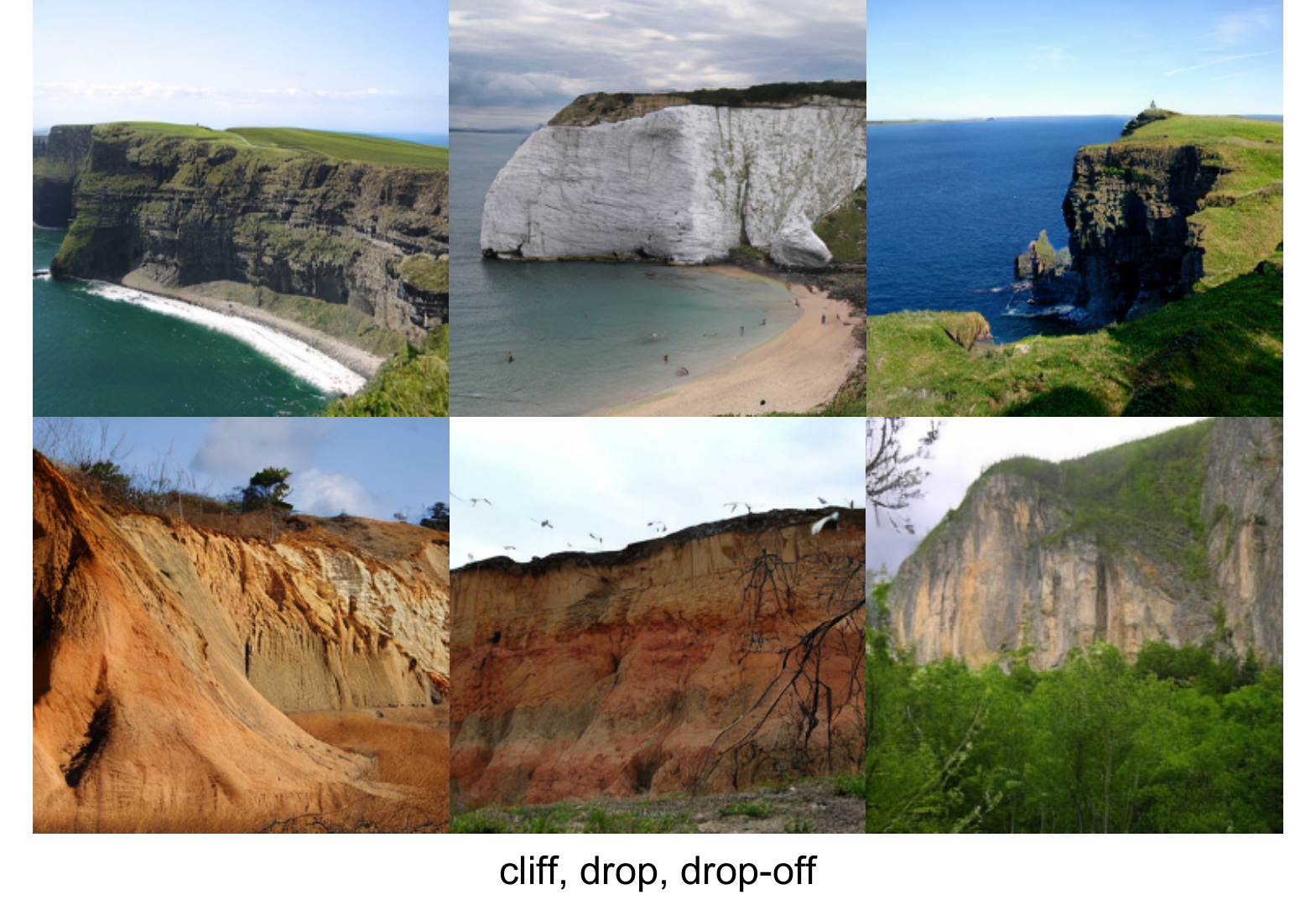}
\caption{\textbf{Class-conditional samples generated by IRD-XL on ImageNet $256\times256$.}}
\label{fig:supp_samples_2}
\end{figure}

We present more visualization results of IRD in Figure~\ref{fig:supp_samples_1} and Figure~\ref{fig:supp_samples_2}.
\clearpage
\onecolumn

\clearpage

\clearpage
\twocolumn

\end{document}